\documentclass[11pt]{article}

\usepackage{acl}
\usepackage{times}
\usepackage{latexsym}
\usepackage[T1]{fontenc}
\usepackage[utf8]{inputenc}
\usepackage{microtype}
\usepackage{graphicx}
\usepackage{fancyvrb}
\usepackage{fvextra}
\usepackage{amsmath}
\usepackage{amssymb}
\usepackage{listings}
\usepackage{multirow}
\usepackage{float}
\usepackage{color}
\usepackage{algorithm}
\usepackage{algpseudocode}
\usepackage[shortlabels]{enumitem}
\usepackage{tabularx}
\usepackage{makecell}
\usepackage{booktabs}
\usepackage{array}
\usepackage{pifont}
\usepackage[table]{xcolor}
\usepackage{ragged2e}
\usepackage{siunitx}
\usepackage{xcolor}

\newcolumntype{L}[1]{>{\raggedright\arraybackslash}p{#1}}
\newcolumntype{C}[1]{>{\centering\arraybackslash}p{#1}}
\newcolumntype{Y}{>{\raggedright\arraybackslash}X}

\title{LIM-Fuse: Automatic Lexical Hate Speech Detection through Anchor Identification and Multi-Source Fusion}
\author{
Breno M. M. U. Cavalcanti\textsuperscript{1},
Camila B. Vieira\textsuperscript{2},
George D. C. Cavalcanti\textsuperscript{1},
Rafael M. O. Cruz\textsuperscript{2} \\
\textsuperscript{1}Universidade Federal de Pernambuco \\
\textsuperscript{2}École de technologie supérieure \\
\small
\texttt{\{bmmuc, gdcc\}@cin.ufpe.br} \\
\small
\texttt{\{camila.barbosa-vieira.1, rafael.menelau-cruz\}@etsmtl.ca}
}

\begin{document}

\maketitle

\begin{abstract}

Lexical hate speech detection requires identifying offensive target terms and combining complementary semantic signals, such as dictionary and LLM-generated definitions, to assess contextual toxicity. Existing methods, however, depend on manually annotated anchors and small generative models. We extend this framework through: (i) a Lexicon Identification Module (LIM) that extracts target terms directly from raw text; (ii) context-aware definitions generated by stronger LLMs; (iii) a comparison of fusion strategies, including concatenation, Stacking, and Cross-Attention; and (iv) an analysis of evaluation protocols. Replacing annotated anchors with LIM predictions preserves or improves classification performance, while stronger LLM definitions provide a stable complementary signal, especially with automatically predicted anchors. Multi-source models outperform the best single-source configuration across all encoders and protocols, with Stacking achieving the strongest generalization performance (78.83 OoV macro-F1). We also show that standard cross-validation can misrepresent lexical generalization because terms with conflicting labels across folds distort results, supporting term-disjoint evaluation as a cleaner benchmark. Code: \url{https://anonymous.4open.science/r/limfuse-5031}.

\end{abstract}

\section{Introduction}
\label{sec:intro}
Automatic hate speech detection is a critical task in Natural Language
Processing (NLP), with direct applications to content moderation and the mitigation of social harm in digital
platforms~\cite{rawat2024hate,mozafari2020hate}.
Most existing approaches operate at the \textit{sentence} level,
classifying entire posts or comments as offensive or not \cite{waseem-hovy-2016-hateful, schmidt-wiegand-2017-survey}. For instance, \citet{waseem-hovy-2016-hateful} frames hate speech detection as binary tweet classification, while more recent work has fine-tuned transformer models such as BERT~\cite{devlin-etal-2019-bert} and its variants for the same sentence-level classification setting \cite{caselli-etal-2021-hatebert}.
Although effective in many scenarios, sentence-level approaches do not
identify which lexical unit carries the offensive load, limiting their
applicability to fine-grained moderation and to studies on offensive
ambiguity.
 
\begin{figure}[t]
    \centering
    \includegraphics[width=\columnwidth]{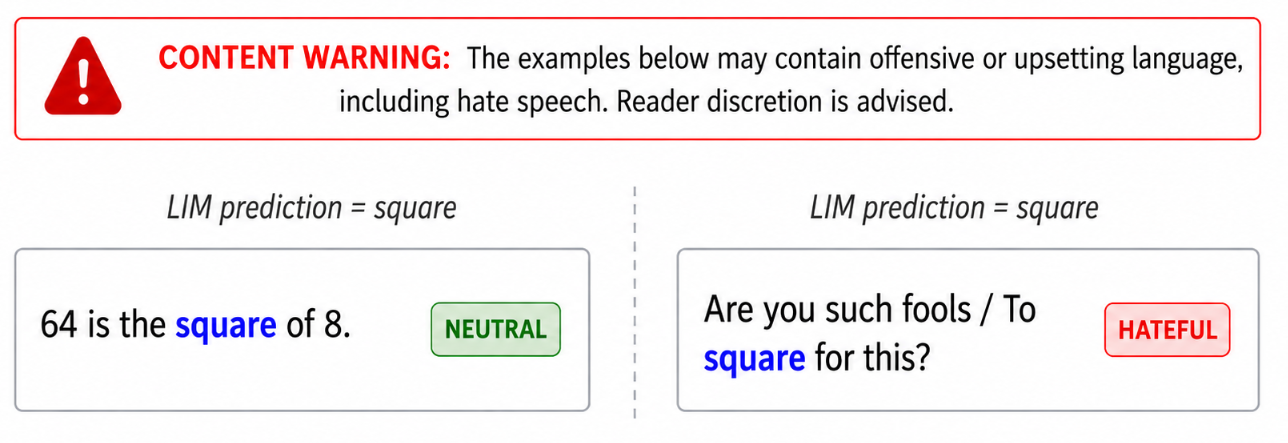}
    \caption{The same term (\textit{square}) is neutral in one context and pejorative in another; LIM identifies the lexical anchor without manual annotation.}
    \label{fig:lim_intro}
\end{figure}

At the \textit{lexical} level, the problem becomes intrinsically
context-dependent~\cite{dinu-etal-2021-computational-exploration}:
the same term can be neutral in one usage and offensive in another.
Figure~\ref{fig:lim_intro} illustrates this with the term \textit{square}: in one sentence it refers to a mathematical concept; in another, it becomes a pejorative label. In both cases our Lexicon Identification Module (LIM) correctly identifies
the anchor from raw text without manual annotation.

\citet{hoeken-etal-2024-hateful} introduced HateWiC, an English hate speech 
dataset of approximately 4,000 sentences in which each sentence is
associated with a \textit{target term} whose offensive potential must
be assessed in context.
Their approach represents each instance through multiple semantic
signals, a word-in-context embedding (WiC), a dictionary definition
(Def), and a T5-generated context-aware definition (T5Def), and
combines subsets of these signals via concatenation. This approach makes explicit that the offensive load of a word is not determined solely by its dictionary definition, but also by the context of the sentence in which it occurs.
 
Despite the progress brought by this formulation, three limitations
remain.
The \textbf{first} is the \textbf{dependency on pre-annotated terms}:
in operational scenarios, only the raw sentence is available, and the
system must identify which lexical unit to evaluate.
The \textbf{second} is how to \textbf{combine semantic signals}
effectively.
Concatenating signals derived from semantically heterogeneous inputs forces a single classifier to implicitly weigh their relative contributions.
This is a non-trivial problem: different combinations yield different
results, and the optimal strategy depends on the reliability of each
signal, which in turn varies with the encoder, the term, and the
evaluation protocol.
The \textbf{third} is the \textbf{quality of generated definitions}:
the T5-based generator used in HateWiC~\cite{hoeken-etal-2024-hateful}
is relatively small and produces definitions of variable quality,
particularly for offensive or derogatory terms that may trigger safety
filters.

\noindent \textbf{Contributions.}
In light of these limitations, this work contributes:
\textbf{(i)} a Lexicon Identification Module (LIM) that uses an LLM to identify the target term directly from raw sentences, removing the pre-annotated-anchor dependency of current lexical-level approaches;
\textbf{(ii)} an investigation of stronger LLMs (Falcon3, Gemma-3, Phi-4, Qwen2.5) as generators for the context-aware definition signal;
\textbf{(iii)} a systematic comparison of signal fusion strategies beyond HateWiC's partial-concatenation baseline, introducing an all-signal concatenation (\texttt{concat-all}), Stacking, and two cross-attention architectures (\textit{Perceiver} and \textit{Bidirectional});
\textbf{(iv)} a methodological recommendation to adopt term-disjoint (OoV) evaluation as the primary protocol for lexical hate speech benchmarks, motivated by mixed-label terms across Random CV folds.


\section{Related Work}
\label{sec:related}

Hate speech detection is inherently challenging: language is context-dependent, and hateful content varies across societal, cultural, and individual dimensions~\cite{sap-etal-2022-annotators,kanclerz-etal-2022-ground, hoeken-etal-2025-just}. We organize prior work along three lines that converge on our contribution.

\noindent \textbf{Sentence-level hate speech detection.}
The dominant paradigm treats hate speech detection as a text classification over complete posts, comments or tweets~\cite{zampieri-etal-2019-semeval,vargas-etal-2022-hatebr, mathew2021hatexplain, salles2025hatebrxplain}.
Fine-tuned language models achieve strong performance on these benchmarks, yet they classify the full utterance as a unit, providing no signal about \emph{which} lexical items drive hatefulness. This may cause them to struggle when the same word appears in both hateful and benign contexts, as the lexical contribution is obscured by the surrounding text.

\noindent \textbf{Lexical and contextual signals.}
A smaller body of work approaches hate speech detection through
word-level or semantic signals rather than whole-sentence
classification. HateWiC~\cite{hoeken-etal-2024-hateful} provides
word-in-context labels for explicit target terms, enabling
lexical-level hatefulness analysis. \citet{hoeken-etal-2025-just}
extend this setting with additional linguistic and annotator-level
annotations, showing that lexical resources can complement
sentential context for contextual hatefulness prediction.
Together, these studies highlight the value of lexical-level
representations, but remain centered on anchored lexical
classification under curated benchmark conditions.

\noindent \textbf{Fusion of complementary lexical signals.}
Prior work has explored mechanisms for combining complementary
signals in hate speech and abusive language detection.
\citet{vasquez-etal-2025-gattention} propose a gated attention
mechanism for integrating contextual representations in abusive
language classification, while ensemble and Stacking approaches
show that combining multiple predictors can improve robustness~\cite{zimmerman-etal-2018-improving,Kucukkaya_Toraman_2025,Yoo2025}.
These results suggest that the integration of heterogeneous signals
is an important modelling choice.

Despite these advances, existing lexical hate speech models typically
assume that the target lexical anchor is already provided as part of the
input. This assumption limits their applicability outside curated
benchmarks, where only raw text is available. Moreover, prior work has
not systematically examined how automatic anchor identification,
context-aware definition generation, and multi-source fusion interact
under both in-domain and term-disjoint generalization. LIM-Fuse addresses
this gap by turning lexical hate speech detection into a fully automatic
pipeline and by comparing alternative strategies for combining
lexical, lexicographic, generative, and sentential signals.

\section{Pipeline for Lexical Hate Speech Detection}
\label{sec:method}

Lexical-level hate speech detection asks which word in a sentence
carries the offensive load, and whether it does so in a given use,
a context-dependent classification problem at the level of a
single lexical anchor~\cite{dinu-etal-2021-computational-exploration}.

Three challenges separate it from its sentence-level counterpart.
\textbf{(i)} In deployment only the raw sentence is available: the
anchor is not pre-annotated and must be identified from the text
itself. \textbf{(ii)} The in-context meaning of an anchor is rarely
captured by a static dictionary entry, so an auxiliary
context-conditioned signal is required, whose quality is bounded
by the generator that produces it. \textbf{(iii)} The resulting
signals, lexicographic definition, contextual definition, anchor
embedding, surrounding sentence, differ in scope and provenance,
and integrating them is not a solved problem.

\begin{figure}[t]
  \centering
  \includegraphics[width=0.9\columnwidth]{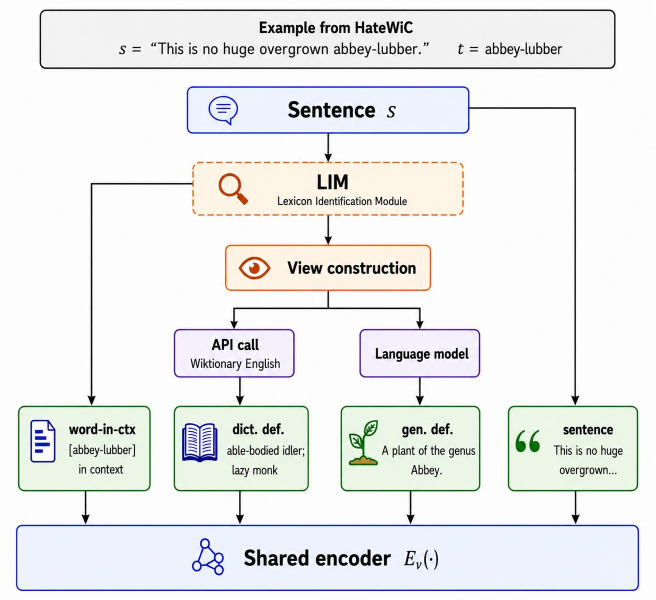}
  \caption{Full pipeline. Given a raw sentence $s$, the
  \textit{LIM} module identifies the target term $t$.
  Four semantic signals (\texttt{WiC}, \texttt{def},
  \texttt{genDef}, \texttt{sent}) are then computed by a frozen
  encoder $E(\cdot)$ and fused by one of the strategies described
  in Section~\ref{subsec:fusion}.}
  \label{fig:pipeline}
\end{figure}

We address these challenges with an end-to-end pipeline
(Figure~\ref{fig:pipeline}): a Lexicon Identification Module (LIM,
Section~\ref{subsec:find_term}) extracts the anchor from raw text; a
generative model produces context-aware definitions
(Section~\ref{subsec:gendef}); the four information sources are
consolidated (Section~\ref{subsec:views}); and a fusion module
(Section~\ref{subsec:fusion}) combines them into a binary
prediction. Unlike prior lexical-level
approaches~\cite{hoeken-etal-2024-hateful,hoeken-etal-2025-just},
which presuppose the anchor as part of the input, our pipeline
operates on raw text end-to-end.

\subsection{Lexicon Identification Module (LIM)}
\label{subsec:find_term}

Lexical hate speech detection is, by construction, an anchored task:
the system must classify the offensive load of a specific word in
context, which presupposes that the word in question has been
identified. When the anchor is given, the problem reduces to
context-dependent classification of a known token; when it is not,
the system must additionally decide which token of the input
sentence is the candidate. In deployment, only the raw sentence is
available and no off-the-shelf annotation marks the lexical
anchor, a gap that, if left unaddressed, makes any anchored model
inapplicable outside curated benchmarks. 

The Lexicon Identification Module (LIM) closes this gap. Given a
raw sentence, an LLM is prompted to identify the token with the
highest contextual offensive potential and to return its normalised
form, suitable for downstream dictionary lookup (the full prompt is
in Appendix~\ref{sec:find_term_prompt}). The module is agnostic to
the choice of LLM.

The empirical question is not whether the LLM recovers a specific
gold lemma, but whether replacing a human-annotated anchor by a
predicted one preserves downstream classification performance.
More details can be found in Section~\ref{sec:findterm_results}

\subsection{Context-Aware Definition Generation}
\label{subsec:gendef}

The contextual definition source provides a context-conditioned
gloss of the anchor: given $(t, s)$, where $t$ is the anchor
identified by LIM and $s$ is the input sentence, a generator
produces a definition of $t$ that reflects its usage in $s$ rather
than a generic sense listing.  See, Figure~\ref{fig:pipeline}.

Its informational value depends on
the generator's capacity to
produce a definition that captures the in-context sense, 
a property that scales with model capability. Prior work relied on
FLAN-T5~\cite{flant5}, a relatively small instruction-tuned model;
we replace it with stronger LLMs (the same set evaluated for LIM, with the choice of generator examined in
Section~\ref{subsec:results_gendef}). The generation prompt is
fixed across generators (Appendix~\ref{sec:gen_prompt}) to isolate
the contribution of generator capacity from prompt variation.

\subsection{Information Sources}
\label{subsec:views}

Let $x = (t, s)$ be an instance composed of a target lexical anchor
$t$ (the output of LIM, Section~\ref{subsec:find_term}) and the sentence
$s$ in which it occurs. We represent $x$ through four complementary
information sources, each encoded by a pre-trained encoder
$E(\cdot)$:
\noindent\textbf{\texttt{WiC (i)}} — the in-context embedding of $t$,
capturing its contextual distributional signature in $s$.

\noindent\textbf{\texttt{def (ii)}} — the embedding of the dictionary
definition of $t$, retrieved from the Wiktionary API%
\footnote{\url{https://en.wiktionary.org/w/api.php}},
capturing its lexicographic sense.

\noindent\textbf{\texttt{genDef (iii)}} — the embedding of the context-aware
definition of $t$ produced by the generator
(Section~\ref{subsec:gendef}), capturing the contextual
sense that a generic dictionary entry does not record.

\noindent\textbf{\texttt{sent (iv)}} — the embedding of the
sentence $s$, exposing the unrestricted surrounding context
to the classifier.
The first three sources extend the formulation of
\citet{hoeken-etal-2024-hateful}; the fourth, \texttt{sent}, is
introduced here so that the surrounding context is available to the
classifier in its raw form, rather than only through the anchor and
its definitions.


\noindent \textbf{Missing signals.}
When the \texttt{def} or \texttt{genDef} fails to return a valid output, we inject a fixed sentinel embedding (vector of zeros), so the classifier can treat absence as an informative feature. Missing entries are not random: they concentrate on rare, slang, or recently coined terms, precisely the vocabulary typical of hate speech contexts. The full Wiktionary lookup procedure is in Appendix~\ref{sec:wiktionary_fallback}.

\subsection{Fusion Strategies}
\label{subsec:fusion}

The four information sources differ in scope and provenance:
\texttt{WiC}, \texttt{def} and \texttt{genDef} are anchored to the target lexical
item, while \texttt{sent} spans the whole sentence. 
This heterogeneity is a feature rather than 
a liability, sources that disagree on an instance carry 
complementary signal, but it also poses a non-trivial integration 
challenge, since naive combination can amplify noise when signals 
conflict. We assess source distinctness via pairwise Maximum Mean 
Discrepancy (Appendix~\ref{sec:mmd_analysis}).

To be comprehensive in our analysis, we evaluate three families 
of fusion mechanisms ordered by expressive capacity, which also 
correspond to three classical fusion stages: \textit{(i)}~\textbf{early 
fusion} via concatenation, where sources are merged before any 
classifier sees them; \textit{(ii)}~\textbf{middle fusion} via 
cross-attention, where sources interact during encoding; and 
\textit{(iii)}~\textbf{late fusion} via Stacking, where an 
independent meta-learner combines classifier scores at decision 
level. This progression allows us to assess whether and at which 
stage integration of heterogeneous signals is most effective.

\noindent \textbf{Concatenation.}
The simplest integration is the direct concatenation of the source
embeddings, fed to an MLP classifier. We evaluate the full
concatenation \textbf{\texttt{concat-all}}, which joins all four
sources (\texttt{WiC}, \texttt{def}, \texttt{genDef},
\texttt{sent}). Concatenation places the entire burden of weighting
sources on the classifier head, which must simultaneously interpret
embeddings of different semantic granularity and implicitly learn their relative
reliability.

\noindent \textbf{Cross-attention.}
Cross-attention provides an adaptive alternative to static
concatenation by conditioning each source on the others through
learned attention weights~\cite{xu2023multimodal}. We evaluate two
fusion architectures:
\begin{itemize}[leftmargin=1.2em,itemsep=2pt,topsep=2pt]
  \item \textbf{Perceiver}~\cite{jaegle2021perceiver}: learnable
    latent queries attend to the four sources as keys/values,
    yielding a compact global representation.
  \item \textbf{Bidirectional}~\cite{nagrani2021attention}: each
    source attends to the remaining sources while also serving as
    key/value, modelling directional source interactions.
\end{itemize}

\noindent \textbf{Stacking.}
A two-stage meta-learning approach~\cite{wolpert1992stacked}.
Specialist classifiers $c_v$ are trained independently on each
source $v \in
\{\texttt{WiC},\texttt{def},\texttt{genDef},\texttt{sent}\}$, and a logistic regression
meta-classifier $\lambda$ combines their output probabilities. In the subjective setting, which accounts for annotator background, we concatenate the
annotator representation \texttt{ann} to each source before training
the specialists, yielding \texttt{WiC-ann}, \texttt{def-ann},
\texttt{genDef-ann}, and \texttt{sent-ann}. The full procedure is in
Appendix~\ref{sec:algorithms_pipeline}. Stacking decouples the
representational decision from the fusion decision, allowing
$\lambda$ to weigh sources by their predictive reliability
rather than by embedding statistics.

\section{Experimental Setup}
\label{sec:experimental}
 

\noindent \textbf{Dataset.} Evaluating the proposed pipeline requires a benchmark that targets hate speech at the lexical level rather than the sentence level, and that provides, per instance, the lexical anchor whose contextual offensiveness is being judged. Sentence-level benchmarks~\cite{mathew2021hatexplain,zampieri-etal-2019-semeval} do not satisfy the second requirement: they label utterances as a whole and do not isolate the word that carries the offensive load, the unit on which LIM operates and on which the four sources (Section~\ref{subsec:views}) are anchored.

We instantiate the pipeline on HateWiC~\cite{hoeken-etal-2024-hateful}, a benchmark explicitly built for this setting, where instances are centered on Wiktionary lexical anchors and their usage sentences. Each
instance pairs a target anchor with a sentence in which the anchor's offensiveness is genuinely context-dependent: the same lemma can occur in both hateful and non-hateful contexts. A detailed overview is provided in Appendix~\ref{sec:dataset_details}.

HateWiC supports two evaluation settings:
\begin{itemize}[leftmargin=1.2em,itemsep=2pt,topsep=2pt]
  \item \textbf{Majority vote.} Three independent annotators rate
    each sentence on a four-point scale (\emph{Not hateful},
    \emph{Weakly hateful}, \emph{Strongly hateful},
    \emph{Cannot decide}); ratings are binarised by merging the two
    hateful classes, and the gold label is the majority across the
    three annotators.
  \item \textbf{Subjective.} Each individual annotation is treated
    as a separate instance, and the model is evaluated against each
    annotator's own label rather than the collective majority. This
    setting preserves the inter-annotator variation that the
    majority vote collapses, reflecting that what counts as hateful
    is itself a function of the reader.
\end{itemize}




\noindent \textbf{Encoders.} We evaluate two pre-trained encoders $E(\cdot)$: \textbf{BERT-base-uncased}~\cite{devlin-etal-2019-bert}, and \textbf{HateBERT}~\cite{caselli-etal-2021-hatebert} to test whether domain adaptation to abusive language modulates the contribution of each semantic source. For both models, downstream classification relies on contextual token embeddings extracted from the last Transformer layer.


\noindent \textbf{Generative Models.} Two components of the pipeline rely on a generative model: anchor
identification by LIM (Section~\ref{subsec:find_term})
and context-aware definition generation for the \texttt{genDef} source
(Section~\ref{subsec:gendef}). We evaluate four LLMs spanning different sizes,
architectures, and training regimes: \textbf{Falcon3} (7B), \textbf{Gemma-3} (12B),
\textbf{Phi-4} (14B), and \textbf{Qwen2.5} (7B); sources can be found in Appendix~\ref{subsec:llm_source}.



\noindent \textbf{Baselines.} We compare the pipeline against two groups of baselines.
\emph{Individual sources and prior concatenations}:
\texttt{WiC}, \texttt{def}, and \texttt{genDef} are evaluated in
isolation via a single MLP head, alongside the two-source
concatenations \texttt{Wic-def} and \texttt{WiC-genDef}, following
\citet{hoeken-etal-2024-hateful}. The fourth source, \texttt{sent},
is introduced in this work and evaluated under the same protocol.

\emph{External single-source attention}: \textbf{GAttention}%
~\cite{vasquez-etal-2025-gattention}, a gated attention mechanism
over the sentence embedding alone, isolates whether the gains come
from multi-source fusion rather than attention over a single input.

\emph{MCS}: \citet{CRUZ2022100194} propose selecting complementary
feature representations and classifiers for hate speech detection
using the full sentence alone. We include their
\texttt{majority\_voting} and \texttt{oracle} as ensemble bounds: the former assesses whether naive fusion of multiple classifiers suffices, without the complementary semantic signals our pipeline generates; the latter is a
theoretical upper bound, selecting the correct classifier per
instance whenever one exists.

For anchor identification, we compare LIM against the
dataset-provided HateWiC target, treating it as the curated anchor
available in the benchmark but absent in raw-text deployment.


\noindent \textbf{Training Details.} All models share a $K{=}10$ outer fold protocol with per-fold hyperparameter tuning via Optuna~\cite{optuna_2019}. Inner CV folds and stopping criteria are configured per model family; the Stacking meta-classifier is fitted on out-of-sample probabilities to prevent leakage. Full training objectives, search spaces, and computational cost are in Appendices~\ref{sec:algorithms_pipeline}, \ref{sec:hparam_space}, and \ref{sec:compute}, respectively.


\noindent \textbf{Evaluation Protocols.} We use two cross-validation protocols that differ in how the
outer folds are constructed; both apply identically to classification
and non-classification analyses (e.g., the anchor-similarity analysis
of Section~\ref{sec:findterm_results}).

\noindent\textbf{(i) Random CV:}
Random partition into disjoint train and test sets, matching the
protocol of prior work on this benchmark for direct
comparability.

\noindent\textbf{(ii) Term-Disjoint CV (OoV):}
Folds are grouped by anchor: no anchor in the test set appears in training, approximating deployment on unseen vocabulary. Random CV, by contrast, allows the same anchor to recur across folds, enabling lexical memorisation. The gap between protocols therefore quantifies how much of the performance reflects contextual reasoning rather than memorisation.

Classification results are reported as macro-F1 (mean and standard
deviation across the 10 outer folds) unless otherwise noted.

\section{Results and Discussion}
\label{sec:resultados}



\subsection{Lexicon Identification Module (LIM)}
\label{sec:findterm_results}
In deployment, no predefined lexical anchor is available, only a raw sentence. LIM bridges this gap by identifying the term with the highest offensive potential directly from the input. The central question is whether this automated prediction is discriminative enough to preserve, or even improve, downstream classification performance, even when it does not exactly match the original annotation.

\noindent \textbf{Lexical alignment with the original annotation.}
Table~\ref{tab:sim_llm_comparison} reports the exact match rate, lexical similarity (normalized Levenshtein distance), and semantic similarity (cosine similarity via \texttt{all-MiniLM-L6-v2})%
\footnote{\url{https://huggingface.co/sentence-transformers/all-MiniLM-L6-v2}}
between each LLM's automated output and the human-annotated dataset. Phi and Gemma lead on both exact match ($\approx$57.5\%) and semantic similarity (cosine $\approx$0.74). Qwen occupies an intermediate position ($51.8\%$ exact match, $0.71$ cosine), while Falcon lags behind the cohort ($46.5\%$ exact match, $0.68$ cosine). 

\begin{table}[hb]
\centering
\caption{Mean Exact Match (excluding special characters), Lexical Similarity (normalized Levenshtein distance), and Semantic Similarity (Cosine similarity via \texttt{all-MiniLM-L6-v2}) between LLM generations and the HateWiC target terms.}
\label{tab:sim_llm_comparison}
\small
\setlength{\tabcolsep}{3pt}
\renewcommand{\arraystretch}{1.15}
\resizebox{0.9\columnwidth}{!}{%
\begin{tabular}{lccc}
\toprule
\textbf{LLM} & \textbf{Exact Match(\%)} & \textbf{Lexical Sim.} & \textbf{Semantic Sim.} \\
\midrule
Falcon3 & $46{.}46$ & $0{.}69$ &$0{.}68$ \\
Gemma3  & $57{.}47$ & $0{.}74$ &$0{.}73$ \\
\textbf{Phi4} & $\mathbf{57{.}51}$ & $\mathbf{0{.}74}$ & $\mathbf{0{.}74}$ \\
Qwen2.5 & $51{.}82$ & $0{.}71$ &$0{.}71$ \\
\bottomrule
\end{tabular}}
\end{table}

Predicted terms that differ from the original annotation are not necessarily wrong. The remaining instances frequently encompass legitimate alternatives, such as morphological variants, multi-word expressions containing the annotated term, and semantically equivalent alternatives that are lexicographically distinct. Given that the original HateWiC targets are restricted to canonical, normalized Wiktionary entries, an exact match rate of up to $57.51\%$ against a formal, rigid lexicographic reference represents a strong alignment result, confirming the viability of the automated proxy. Appendix~\ref{sec:appendix_findterm_examples} illustrates the range of divergence patterns between predicted and annotated terms. 

Given its strongest alignment, we adopt Phi-4 as the reference model for the remaining analyses.

\noindent \textbf{Impact on downstream classification.}
Table~\ref{tab:partialdelta_only_terms_nomixup} reports the performance gains obtained by replacing manual term annotations with LIM predictions using Phi-4, across fusion strategies and evaluation protocols. Results for all LLMs are in Appendix~\ref{sec:appendix_full_deltas}.

\definecolor{posgreen}{RGB}{180,210,180}
\definecolor{negnred}{RGB}{210,180,180}

\newcommand{\goodcell}[1]{\cellcolor{posgreen}$#1$}
\newcommand{\badcell}[1]{\cellcolor{negnred}$#1$}

\begin{table}[htpb]
\centering
\caption{Performance gains ($\Delta$ Macro-F1, p.p.) from replacing manual term annotations with \textit{LIM} predictions (Phi4). Positive values indicate improvement over the annotated baseline.}
\label{tab:partialdelta_only_terms_nomixup}
\small
\setlength{\tabcolsep}{3pt}
\renewcommand{\arraystretch}{1.15}
\resizebox{0.8\columnwidth}{!}{%
\begin{tabular}{l cc cc}
\toprule
& \multicolumn{2}{c}{\textbf{hateBERT}} & \multicolumn{2}{c}{\textbf{bert-base}} \\
\cmidrule(lr){2-3}\cmidrule(lr){4-5}
\textbf{Approach}
  & \textbf{Random} & \textbf{OoV}
  & \textbf{Random} & \textbf{OoV} \\
\midrule
{\texttt{Wic}}
  & \goodcell{+0{.}18} & {-0{.}97} & {-1{.}81} & \goodcell{+0{.}57} \\
{\texttt{def}}
  & {-0{.}27} & \goodcell{+0{.}73} & {-0{.}50} & \goodcell{+1{.}06} \\
{\texttt{genDef}}
  & \goodcell{+3{.}00} & \goodcell{+3{.}86} & \goodcell{+3{.}66} & \goodcell{+5{.}19} \\
{\texttt{Wic-def}}
  & \goodcell{+0{.}24} & \goodcell{+0{.}08} & {-1{.}07} & \goodcell{+0{.}29} \\
{\texttt{Wic-genDef}}
  & \goodcell{+6{.}30} & \goodcell{+1{.}71} & \goodcell{+0{.}92} & \goodcell{+1{.}33} \\
\midrule
{\texttt{Perceiver}}
  & \goodcell{+5{.}32} & {-0{.}79} & \goodcell{+4{.}16} & {-0{.}06} \\
{\texttt{Bidirectional}}
  & \goodcell{+6{.}61} & \goodcell{+1{.}08} & \goodcell{+6{.}61} & \goodcell{+0{.}96} \\
\midrule
{\texttt{Stacking}}
  & {-0{.}19} & \goodcell{+1{.}21} & \goodcell{+0{.}51} & \goodcell{+0{.}62} \\
\bottomrule
\end{tabular}}
\end{table}

Two patterns emerge. Under Random CV, automatic LIM predictions yield consistent gains across fusion strategies, most notably for Perceiver and Bidirectional, which improve by up to $+6.6$~p.p. across both encoders. Under OoV, gains are more modest, as expected under a stricter protocol, but more stable, with the direction remaining predominantly positive. This suggests that LLM-predicted terms are at least as discriminative as the original annotations, and in some cases likely better aligned with the encoder's representational space.

\noindent \textbf{Where sensitivity remains.}
Vulnerability is most visible in the approaches that depend directly on the predicted term: \texttt{WiC} and \texttt{def} in isolation show mixed results, with occasional negative deltas under both protocols. In contrast, approaches that use the predicted term as generative context (\texttt{genDef} and \texttt{WiC-genDef}) show consistent positive gains, suggesting that the LLM extracts useful offensive signal even when the surface form diverges from the original annotation. Multi-source fusion strategies absorb this variability, as the remaining signals compensate for any noise.

\noindent \textbf{Summary.}
These results support a single defensible claim: \textbf{LIM removes the dependency on annotated terms while preserving, and often improving, downstream classification performance.} Phi and Gemma are the most reliable LLM choices for term identification, and multi-source fusion is the most robust strategy when the predicted term diverges from the original annotation.

\subsection{Context-Aware Generated Definitions}
\label{subsec:results_gendef}
Since LIM already identifies the offensive term in context, a natural extension is to use the same model for definition generation, leveraging its contextual awareness to produce richer definitions than a generic generator. Table~\ref{tab:partial_delta_unified_random_oov} reports the gains obtained when Phi-4 handles both term identification and context-aware definition generation. Complete results per LLM are in Appendix~\ref{sec:appendix_full_deltas}.
 
The results closely mirror Table~\ref{tab:partialdelta_only_terms_nomixup}:
term identification sets the ceiling, while generator quality is a secondary lever, most visible under Random CV. Coupling LIM with a stronger generator does not degrade performance and adds a stable
complementary signal. An instance-hardness analysis
\citep{smith2014instance} over the same folds corroborates this asymmetry: under a predicted anchor, \texttt{def} no longer reduces hardness, while \texttt{genDef} becomes the largest single-source gain
(Appendix~\ref{sec:instance_hardness}). Appendix~\ref{sec:appendix_gendef_examples} gives examples where Phi-4
produces more context-sensitive definitions than FlanT5.

  \begin{table}[htpb]
  \centering
 \caption{Performance gains ($\Delta$ Macro-F1, p.p.) from replacing both manual term annotations and the FLAN-T5 generator with Phi4 for LIM and context-aware definition generation. Positive values indicate improvement over the annotated baseline; green cells indicate configurations where adding stronger generation matches or improves upon LIM alone (Table~\ref{tab:partialdelta_only_terms_nomixup}).}
  \label{tab:partial_delta_unified_random_oov}
  \small
  \setlength{\tabcolsep}{3pt}
  \renewcommand{\arraystretch}{1.15}
  \resizebox{0.8\columnwidth}{!}{%
\begin{tabular}{l cc cc}
\toprule
& \multicolumn{2}{c}{\textbf{hateBERT}} & \multicolumn{2}{c}{\textbf{bert-base}} \\
\cmidrule(lr){2-3}\cmidrule(lr){4-5}
\textbf{Approach}
  & \textbf{Random} & \textbf{OoV}
  & \textbf{Random} & \textbf{OoV} \\
\midrule
  {\texttt{genDef}}
    & \goodcell{+3{.}06} & \goodcell{+4{.}11} & {+3{.}31} & {+2{.}64} \\
  {\texttt{Wic-genDef}}
    & {+6{.}13} & {+1{.}45} & \goodcell{+1{.}19} & {+1{.}02} \\
  \bottomrule
  {\texttt{Perceiver}}
    & \goodcell{+5{.}32} & \goodcell{-0{.}79} & \goodcell{+4{.}16} & \goodcell{-0{.}06} \\
  {\texttt{Bidirectional}}
    & \goodcell{+6{.}61} & \goodcell{+1{.}08} & \goodcell{+6{.}61} & \goodcell{+0{.}96} \\
  \bottomrule
  {\texttt{Stacking}}
    & \goodcell{+0{.}52} & {+0{.}16} & \goodcell{+0{.}52} & \goodcell{+1{.}36} \\
  \bottomrule
  \end{tabular}}
  \end{table}

\subsection{Multi-Source Fusion Strategies}
\label{subsec:results_fusion}
Table~\ref{tab:comparativo_random_oov_baseline} reports macro-F1 under both evaluation protocols. We examine whether combining multiple information sources consistently outperforms any single one, which fusion strategy best balances peak performance with robustness to unseen terms, and whether attention alone explains the gains.
\begin{table*}[t]
\centering
\caption{Macro-F1 (\%) on HateWiC under Random CV and Out-of-Vocabulary (OoV) protocols. Values are mean (standard deviation) across 10 folds; (HW) denotes approaches present in the original HateWiC setup. Wilcoxon signed-rank test ($\alpha = 0.05$) against \texttt{Stacking} as reference: $-$ inferior, $\circ$ equivalent, $+$ superior. Best result in bold. Pairwise tests are conducted without correction for multiple comparisons.}
\label{tab:comparativo_random_oov_baseline}
\small
\setlength{\tabcolsep}{4pt}
\renewcommand{\arraystretch}{1.15}
\resizebox{0.8\textwidth}{!}{%
\begin{tabular}{ll cc cc}
\toprule
& & \multicolumn{2}{c}{\textbf{hateBERT}} & \multicolumn{2}{c}{\textbf{bert-base-uncased}} \\
\cmidrule(lr){3-4} \cmidrule(lr){5-6}
\textbf{Type} & \textbf{Approach} & \textit{Random} & \textit{OoV} & \textit{Random} & \textit{OoV} \\
\midrule
\multirow{8}{*}{\textit{Baseline}}
  & \texttt{(HW) WiC}
    & $70{.}70\,(1{.}68)^{-}$     & $73{.}83\,(3{.}37)^{-}$
    & $66{.}71\,(10{.}09)^{-}$    & $73{.}39\,(3{.}47)^{-}$ \\
  & \texttt{(HW) def}
    & $72{.}43\,(2{.}20)^{\circ}$ & $75{.}08\,(4{.}81)^{-}$
    & $71{.}86\,(2{.}01)^{-}$     & $74{.}22\,(2{.}74)^{-}$ \\
  & \texttt{(HW) genDef}
    & $66{.}82\,(2{.}27)^{-}$     & $68{.}69\,(3{.}98)^{-}$
    & $66{.}48\,(2{.}69)^{-}$     & $67{.}73\,(3{.}41)^{-}$ \\
  & \texttt{(HW) WiC-def}
    & $74{.}13\,(1{.}58)^{\circ}$ & $77{.}34\,(3{.}79)^{-}$
    & $73{.}84\,(2{.}29)^{\circ}$ & $77{.}98\,(3{.}72)^{\circ}$ \\
  & \texttt{(HW) WiC-genDeff}
    & $71{.}08\,(1{.}80)^{-}$     & $73{.}86\,(3{.}71)^{-}$
    & $70{.}21\,(5{.}11)^{-}$     & $74{.}51\,(3{.}42)^{-}$ \\
  & \texttt{sent}
    & $68{.}99\,(2{.}07)^{-}$     & $73{.}70\,(1{.}84)^{-}$
    & $69{.}59\,(1{.}47)^{-}$     & $73{.}81\,(2{.}92)^{-}$ \\
  & \texttt{concat-all}
    & $\mathbf{79{.}52}\,(1{.}68)^{+}$ & $78{.}21\,(3{.}37)^{\circ}$
    & $74{.}49\,(9{.}08)^{\circ}$      & $78{.}34\,(3{.}65)^{\circ}$ \\
\cmidrule(lr){2-6}
  & GAttention
    & $62{.}04\,(4{.}33)^{-}$     & $62{.}31\,(4{.}36)^{-}$
    & $64{.}40\,(2{.}69)^{-}$     & $65{.}43\,(4{.}66)^{-}$ \\
\midrule
\multirow{2}{*}{\textit{Cross-Attention}}
  & Perceiver
    & $72{.}88\,(2{.}24)^{\circ}$ & $77{.}47\,(3{.}97)^{\circ}$
    & $74{.}03\,(2{.}15)^{\circ}$ & $77{.}21\,(3{.}21)^{-}$ \\
  & Bidirectional
    & $73{.}22\,(1{.}97)^{\circ}$ & $77{.}19\,(3{.}41)^{-}$
    & $73{.}61\,(2{.}43)^{\circ}$ & $77{.}82\,(3{.}10)^{\circ}$ \\
\midrule
\multirow{2}{*}{\textit{MCS}}
  & \texttt{majority\_voting}
    & \multicolumn{4}{c}{Random: $68{.}28\,(2{.}18)^{-}$ \quad OoV: $66{.}08\,(3{.}44)^{-}$} \\
  & \texttt{oracle}
    & \multicolumn{4}{c}{Random: $99{.}43\,(0{.}46)$ \quad OoV: $99{.}27\,(0{.}57)$} \\
\midrule
{\textit{Meta-learning}}
  & Stacking
    & $73{.}60\,(1{.}84)$         & $78{.}83\,(3{.}52)$
    & $74{.}14\,(1{.}60)$         & $78{.}53\,(3{.}08)$ \\
    
\bottomrule
\end{tabular}}
\end{table*}

\noindent \textbf{Combining information sources consistently helps.}
Across all fusion strategies, combining multiple sources outperforms any single one. This holds for simple concatenation
(\texttt{Wic-def} $>$ \texttt{WiC}, \texttt{def}), for Stacking,
and for Cross-Attention, suggesting that the benefit is not
specific to any particular fusion mechanism, but reflects the
complementarity of the sources themselves. This complementarity is further supported by the centroid
geometry analysis (Appendix~\ref{sec:centroid_analysis}):
all four sources exhibit statistically significant
class-conditional separation (FDR-corrected $p < 0.05$),
yet with different centroid distances, suggesting that each
source contributes a distinct discriminative signal rather
than redundant information.

\noindent \textbf{Performance tiers under Random CV.}
Under Random CV, \texttt{Wic-def} concatenation, Stacking, and Cross-Attention form a statistically indistinguishable upper tier (Wilcoxon, $\alpha{=}0.05$), all well above single-source baselines. \texttt{concat-all} peaks highest (79.52\% with hateBERT), but its standard deviation spikes to 9.08~p.p.\ under \texttt{bert-base}, revealing strong encoder sensitivity and making it an unreliable choice in practice.

The external GAttention~\cite{vasquez-etal-2025-gattention} baseline, which applies a gated attention mechanism over a single input representation, lags 9--12~p.p.\ behind, confirming that the architectural advantage of cross-attention lies not in the attention mechanism itself, but in having multiple distinct sources to attend over and be conditioned by.

The MCS baselines further support this point: despite leveraging multiple classifiers, fixed combination rules such as \texttt{majority\_voting} lag well behind Stacking, confirming that the benefit lies not in the presence of multiple classifiers, but in learning how to combine them. The \texttt{oracle} upper bound ($99.43\%$) reveals that the information is there, the bottleneck is the combination strategy.

\noindent \textbf{The tier reorganizes under OoV.}
Under OoV, Stacking and \texttt{concat-all} emerge as the strongest strategies, statistically equivalent and leading the remaining approaches. Cross-attention and \texttt{Wic-def} cluster in a lower band (77.2--78.0\%). However, \texttt{concat-all}'s high variance under Random CV makes it an unreliable choice. Stacking, consistent across both protocols and encoders, is therefore the most defensible choice when generalization to unseen terms is the priority. 
A qualitative analysis further shows that the meta-learner effectively arbitrates conflicting signals, where single-source approaches fail, leveraging \texttt{genDef} to capture contextual toxicity that formal dictionaries miss (Appendix~\ref{sec:qualitative}). 

\noindent \textbf{Subjective setting.}
We also compare our fusion-based approach with HWV~\citep{hoeken-etal-2025-just}. For this comparison, we use HateWiC as the base dataset and report the HWV results directly as published. Unlike HWV, which extends HateWiC with additional linguistic and annotator-level features, our comparison does
not rely on further feature enrichment. Instead, we reuse the available
textual and profile-based signals and vary only how these signals are
combined.

Table~\ref{tab:main_subjective_compact} shows that the best HWV baseline
reaches $70.42\%$ accuracy with
\texttt{WiC + WikDef + ann\textsubscript{id}}. Under the same
instance-based subjective protocol, our strongest single MLP combination,
\texttt{WiC+def+profile}, reaches $76.45\%$, while
\texttt{Stacking (all+profile)} further improves accuracy to $77.69\%$.
This corresponds to a gain of $+7.27$ percentage points over the best
HWV baseline. Following 
\citet{hoeken-etal-2025-just}, we also report Annotator Agreement (AA).
The highest AA is obtained by the HWV
\texttt{WikDef + ann\textsubscript{id}} baseline, whereas
\texttt{Stacking} obtains a competitive AA of $0.693$.
Thus, the accuracy gain should be interpreted as evidence that learned
multi-source fusion can better exploit the available signals, rather
 than as a consequence of introducing additional linguistic or
annotator-derived features. Complete subjective-scenario results,
including all source combinations under Random CV and OoV, are reported
in Appendix~\ref{sec:appendix_subjective}.

\begin{table}[t]
\centering
\caption{Comparison under the subjective instance-based protocol. 
Full results in Appendix~\ref{sec:appendix_subjective}.}
\label{tab:main_subjective_compact}
\small
\setlength{\tabcolsep}{5pt}
\renewcommand{\arraystretch}{1.12}
\begin{tabular}{lcc}
\toprule
\textbf{Approach} & \textbf{Acc. (\%)} & \textbf{AA} \\
\midrule
\multicolumn{3}{l}{\textit{HWV baselines}} \\
WiC + WikDef & 70.03 & 0.452 \\
WikDef + ann\textsubscript{id} & 68.28 & \textbf{0.732} \\
WiC + WikDef + ann\textsubscript{id} & 70.42 & 0.638 \\
\midrule
\multicolumn{3}{l}{\textit{Our selected combinations}} \\
\texttt{WiC+def} & 75.21 & 0.452 \\
\texttt{WiC+def+profile} & 76.45 & 0.623 \\
\texttt{Stacking} & \textbf{77.69} & 0.693 \\
\bottomrule
\end{tabular}
\end{table}


\noindent \textbf{Methodological implication.}
A counterintuitive pattern emerges: OoV macro-F1 exceeds Random CV in 21 of the 22 encoder-specific configurations of
Table~\ref{tab:comparativo_random_oov_baseline}, including the \texttt{WiC}-only baseline ($+6.7$~p.p.\ with \texttt{bert-base}). This is not because OoV is easier, but because Random CV is noisier. Of the 826 unique terms, 367 are \emph{mixed}, the same term appears with contradictory labels depending on context. Under Random CV, $\sim$93\% of test terms also occur in training, and 26.7\% of test instances carry a label that contradicts the majority label of the same term in the training fold, actively penalizing any model that relies on term identity. Under OoV, term overlap is zero, forcing the classifier to exploit the encoder's offensiveness geometry rather than memorize token-specific noise. Since the pure-vs.-mixed ratio is preserved across protocols (30.2/69.8\%), the gain is not a distributional artifact. We therefore recommend OoV as the primary evaluation protocol for lexical hate speech benchmarks, as it provides a cleaner measure of semantic generalization.



\section{Conclusion}
\label{sec:conclusion}

This work presented LIM-Fuse, a pipeline for lexical hate speech detection that removes the dependency on manual term annotations via an LLM-based Lexicon Identification Module (LIM), enriches semantic signal through stronger context-aware definition generation, and systematically compares fusion strategies ranging from concatenation to meta-learning and cross-attention. Combining multiple information sources consistently outperforms any single one, with Stacking achieving the best generalization (78.83\% OoV macro-F1) and Phi-4 and Gemma-3 emerging as the most reliable components for term identification. Our analysis also reveals that reporting only standard cross-validation may give a misleading picture of generalization in lexical tasks; we recommend term-disjoint evaluation as the primary protocol for such benchmarks. Future work includes extending the approach to other languages and hate speech domains, and exploring alternative meta-classifiers and attention architectures for multi-source fusion.

\section{Limitations}
\label{sec:limitations}
 
A primary bottleneck for this LLM-driven augmentation pipeline lies
in the rigid alignment and safety guardrails of modern language models.
Across all evaluated architectures, a pervasive two-fold behavioral 
failure was observed when processing the toxic lexicons intrinsic to
hate speech evaluation.
First, models frequently triggered \emph{over-refusal} mechanisms,
outright declining to define or extract target terms that flagged
their internal safety filters.
Second, the models suffered from \emph{contextual misattribution}:
they misinterpreted the offensive sentences or hateful target terms
embedded in the data as direct, interpersonal insults aimed at
themselves.
This caused the LLMs to derail into defensive, apologetic, or meta-conversational tangents, frequently apologizing for perceived insensitivity, addressing non-existent prompt 
errors, or pleading for a more respectful dialogue, instead of objectively analyzing the text.
Because this personification and over-refusal behavior occurred across
all tested models, it injected considerable structural noise into the
generated outputs.

Although Term-Disjoint folds ensure no gold anchor in the test set
appears in training, the \textit{LIM} may normalize a
predicted lemma to a surface form that coincides with a training-fold
anchor.
We measure this residual leakage per fold: Phi-4~\textbf{3.3\%}, Qwen2.5~\textbf{3.7\%},
Falcon3~\textbf{4.4\%}, and Gemma-3~\textbf{9.1\%}.
Since leakage would be expected to inflate OoV performance, the modest
and consistent gains reported in Table~\ref{tab:partialdelta_only_terms_nomixup}
suggest the results are not an artifact of this effect.

HateWiC labels are anchored to the original Wiktionary target term, so when LIM's prediction diverges, the label transfers across closely related but technically distinct anchors. This is mitigated by LIM's strong alignment with the gold ($\approx 57.5\%$ exact match, $\approx 0.74$ cosine for Phi-4 and Gemma-3, with mismatches concentrated on morphological and semantic variants) and by the preserved downstream performance under substitution (Table~\ref{tab:partialdelta_only_terms_nomixup}).

Additionally, our evaluation is conducted on a single English dataset
(HateWiC); generalization to other languages and hate speech domains
remains an open question we plan to address in future work.

Our use of AI-based assistants and the ethical use of all artifacts
are documented in Appendices~\ref{sec:ai_assistants}
and~\ref{app:artifact-use}, respectively.
 
Finally, we do not include non-LLM baselines for LIM (e.g., lexicon
heuristics, sequence taggers, or span-prediction models), which would
allow isolating the specific contribution of LLMs for target
identification.

\bibliography{custom}

\appendix
\section{Prompts And LLMs sources}
\label{sec:prompts}

\subsection{LIM Prompt}
\label{sec:find_term_prompt}

Figure~\ref{fig:find_term_prompt} shows the prompt used by LIM to automatically select the term with the
highest probability of being used as hateful depending on the context.

\begin{figure*}[ht]
\centering
\begin{minipage}{0.98\textwidth}
\begin{Verbatim}[fontsize=\footnotesize, frame=single,
                 breaklines=true, breakanywhere=true]
System message:
"You are a linguistic expert analyzing potentially hateful language.
You must return only valid JSON."

User message:
"Given this sentence, identify the term that has the most probability
to be used as hateful depending on the context.

Sentence: "{sentence}"

Return your response as a JSON object with exactly two fields:
- "exact_term": the term exactly as it appears in the sentence
  (including any misspellings, plural forms, etc.)
- "normalized_term": the corrected form of the term in
  singular/infinitive form for dictionary lookup

Example response format:
{"exact_term": "abortionists", "normalized_term": "abortionist"}

Only return the JSON object, nothing else."
\end{Verbatim}
\end{minipage}
\caption{Prompt used by LIM to automatically
identify the term with the highest probability of being used as hateful
depending on the context.}
\label{fig:find_term_prompt}
\end{figure*}

\subsection{Context-Aware Definition Generation Prompt}
\label{sec:gen_prompt}
 
Figure~\ref{fig:gen_prompt} shows the prompt used to generate the
\texttt{genDef} signal. The sentence provides the disambiguating context,
and the target term anchors the definition request. This format is
intentionally minimal: it replicates the input structure used by
\citet{hoeken-etal-2024-hateful} with FLAN-T5, allowing a direct
comparison when the generator is replaced by a stronger LLM.
 
\begin{figure}[htpb]
\centering
\begin{minipage}{0.95\columnwidth}
\begin{Verbatim}[fontsize=\small, frame=single,
                 breaklines=true, breakanywhere=true]
[SENTENCE] What is the definition of [TERM]?
\end{Verbatim}
\end{minipage}
\caption{Prompt used to generate the context-aware definition
(\texttt{genDef} signal). \texttt{[SENTENCE]} is replaced by the full
input sentence and \texttt{[TERM]} by the target term identified
by LIM or provided by the dataset annotation.}
\label{fig:gen_prompt}
\end{figure}
 
\subsection{LLMs sources}
\label{subsec:llm_source}
The LLM sources used in this work correspond to the official model repositories
available on Hugging Face.\footnote{
Falcon3: \url{https://huggingface.co/tiiuae/Falcon3-7B-Instruct};
Gemma-3: \url{https://huggingface.co/google/gemma-3-12b-it};
Phi-4: \url{https://huggingface.co/microsoft/phi-4};
Qwen2.5: \url{https://huggingface.co/Qwen/Qwen2.5-7B-Instruct}.
}

\section{Wiktionary Lookup and Fallback Procedure}
\label{sec:wiktionary_fallback}

Dictionary definitions for the \texttt{def} signal are retrieved
from the English Wiktionary via its MediaWiki API. For each
normalized term, the lookup proceeds through three fallback
stages: \textbf{(i)} an exact match on the normalized form;
\textbf{(ii)} a plural fallback that strips a trailing \textit{s}
and retries; and \textbf{(iii)} a spelling fallback that queries
the Wiktionary OpenSearch API for the closest suggestion and
retries on the returned candidate. Up to three definitions are
extracted from the English section of the page and joined by a
separator. If all three stages fail, the definition is declared
missing and replaced by the sentinel embedding described in
Section~\ref{subsec:views}.

\section{Source Complementarity: Pairwise MMD Analysis}
\label{sec:mmd_analysis}

\begin{figure}[t]
    \centering
    \includegraphics[width=\columnwidth]{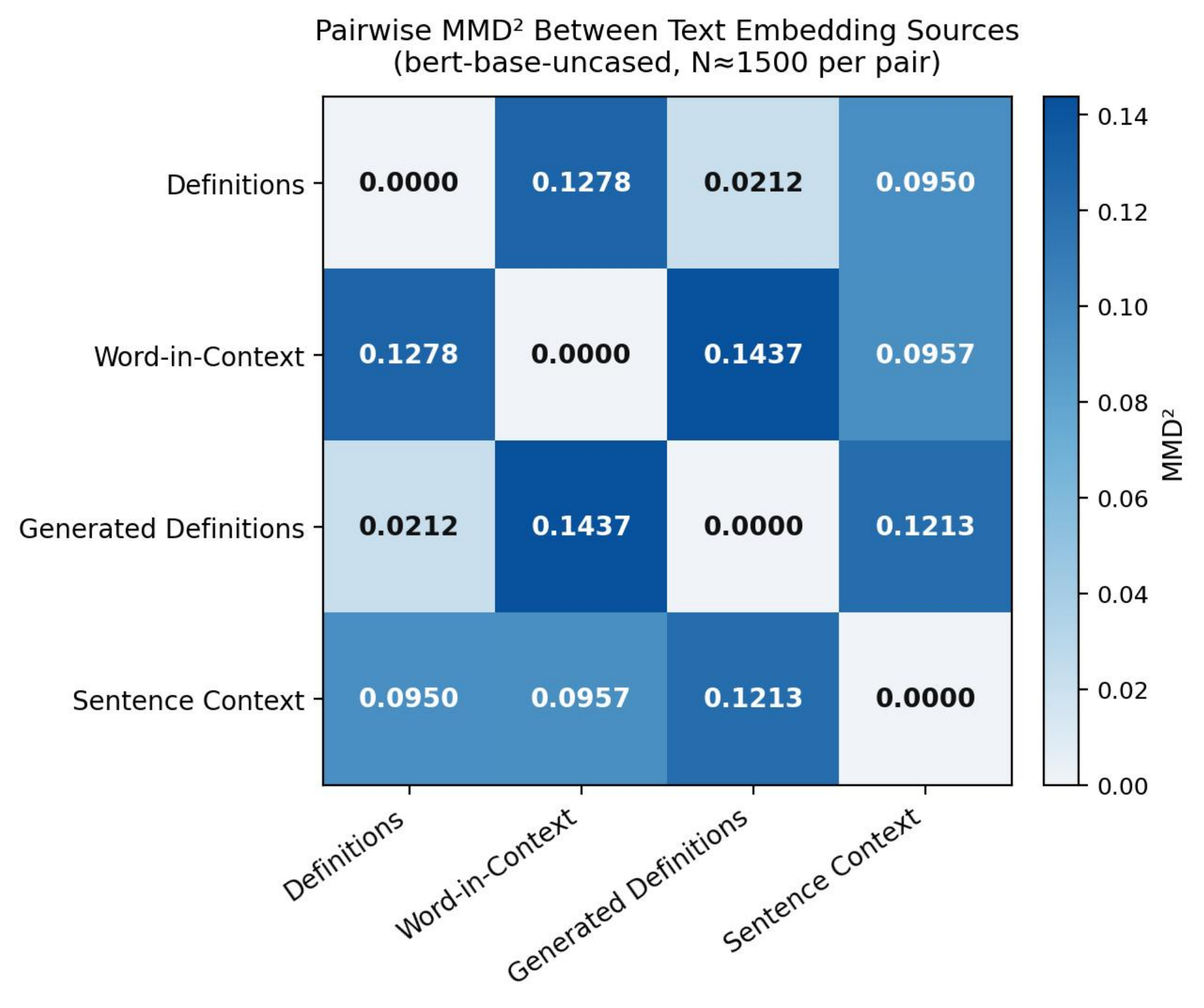}
    \includegraphics[width=\columnwidth]{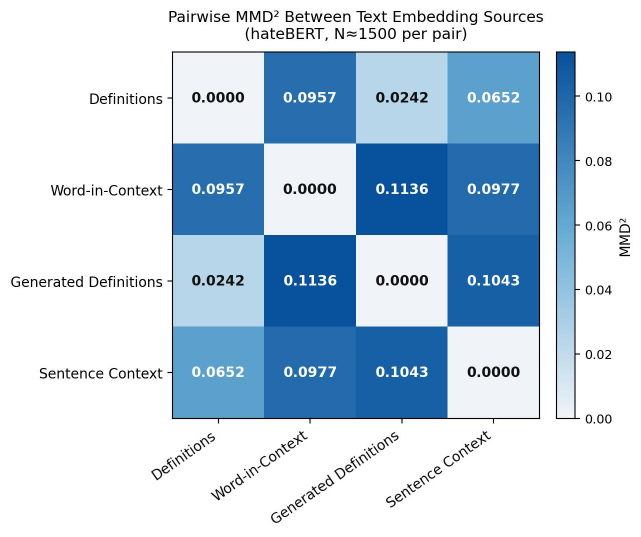}
    \caption{Pairwise MMD$^2$ between information sources
    under \texttt{bert-base-uncased} (top) and
    \texttt{hateBERT} (bottom). All off-diagonal values
    are positive, confirming distributional distinctness
    across sources despite the shared encoder.}
    \label{fig:mmd_heatmaps}
\end{figure}

To verify that the four information sources occupy statistically
distinct regions of the embedding space despite sharing the same
frozen encoder, we compute pairwise Maximum Mean
Discrepancy~\citep{gretton2012kernel} (MMD$^2$) between all source
pairs. Figure~\ref{fig:mmd_heatmaps} reports results for both
encoders; following the figure labels, \texttt{Word-in-Context},
\texttt{Definitions}, \texttt{Generated Definitions} and
\texttt{Sentence Context} denote \texttt{WiC}, \texttt{def},
\texttt{genDef} and \texttt{sent}, respectively.

All off-diagonal values are substantially greater than zero, so no
source is a redundant copy of another. The two largest divergences
both involve \texttt{WiC} (MMD$^2 \approx 0.13$--$0.14$ with
\texttt{bert-base-uncased}), reflecting the distributional distance
between usage-example text and the definitional or sentential
sources. The smallest off-diagonal value separates \texttt{def} from
\texttt{genDef} (MMD$^2 \approx 0.02$), consistent with their shared
definitional register, yet still non-negligible: even the two most
similar sources do not collapse onto each other. These results
empirically ground the claim in Section~\ref{subsec:views} that the
fusion problem is non-trivial, since a classifier operating on
concatenated representations must implicitly arbitrate between
sources whose embeddings are distributionally distinct.

\section{Stacking Pipeline Algorithms}
\label{sec:algorithms_pipeline}

Algorithms~\ref{alg:treino_features} and~\ref{alg:teste_features} detail,
respectively, the training and inference procedures of the Stacking
baseline pipeline. The key step of Algorithm~1 is the construction of
\textbf{out-of-sample} meta-features (lines 10--17), which prevents
information leakage into the meta-classifier $\lambda$.

\begin{algorithm}[htpb]
\caption{Stacking training with signal-specialist classifiers}
\label{alg:treino_features}
\small
\begin{algorithmic}[1]
\Require Dataset $\mathcal{D}=\{(x_i,y_i)\}_{i=1}^n$, with instances $x_i=(t_i,s_i)$
\Require Encoder $E(\cdot)$; $K$-fold procedure; algorithm \textsc{Fit}(\,)
\Ensure Specialists $\{c_{\mathrm{term}},c_{\mathrm{def}},c_{\mathrm{genDef}},c_{\mathrm{sent}}\}$ and meta-classifier $\lambda$
\Statex
\State \textbf{Representation extraction}
\For{$i \gets 1$ \textbf{to} $n$}
    \State $z_{i,\mathrm{term}} \gets E(\text{word-in-context}(t_i,s_i))$
    \State $z_{i,\mathrm{def}} \gets E(\text{def\_definition}(t_i))$
    \State $z_{i,\mathrm{genDef}}  \gets E(\text{generated\_definition}(t_i,s_i))$
    \State $z_{i,\mathrm{sent}} \gets E(s_i)$
\EndFor
\Statex
\State \textbf{Stage 1: Out-of-sample meta-features}
\State Initialize $\mathbf{P}_v \in \mathbb{R}^{n \times m}$ for each $v$
\For{each \textbf{fold} $k \in \{1,\dots,K\}$}
    \State Define indices $\mathcal{I}^{(k)}_{\mathrm{tr}}$ and $\mathcal{I}^{(k)}_{\mathrm{va}}$
    \For{each signal $v$}
        \State $c^{(k)}_v \gets \textsc{Fit}(\{(z_{i,v},y_i)\}_{i\in \mathcal{I}^{(k)}_{\mathrm{tr}}})$
        \State $\mathbf{P}_{v}[i,:] \gets c^{(k)}_v(z_{i,v}) \;\; \forall i \in \mathcal{I}^{(k)}_{\mathrm{va}}$
    \EndFor
\EndFor
\Statex
\State \textbf{Stage 2: Meta-classifier training}
\State $\tilde{x}_i = [\mathbf{P}_{\mathrm{term}}[i,:];\mathbf{P}_{\mathrm{def}}[i,:];\mathbf{P}_{\mathrm{genDef}}[i,:];\mathbf{P}_{\mathrm{sent}}[i,:]]$
\State $\lambda \gets \textsc{Fit}(\{(\tilde{x}_i,y_i)\}_{i=1}^n)$
\Statex
\State \textbf{Stage 3: Specialist retraining}
\State $c_v \gets \textsc{Fit}(\{(z_{i,v},y_i)\}_{i=1}^n)$ for each $v$
\State \Return $\{c_{\mathrm{term}},c_{\mathrm{def}},c_{\mathrm{genDef}},c_{\mathrm{sent}},\lambda\}$
\end{algorithmic}
\end{algorithm}

\begin{algorithm}[htpb]
\caption{Stacking inference}
\label{alg:teste_features}
\small
\begin{algorithmic}[1]
\Require Instance $x=(t,s)$; encoder $E(\cdot)$
\Require Specialists and meta-classifier $\lambda$
\Ensure Prediction $\hat{y}$
    \State $z_{\mathrm{term}} \gets E(\text{word-in-context}(t,s))$
\State $z_{\mathrm{def}} \gets E(\text{def\_definition}(t))$
\State $z_{\mathrm{genDef}}  \gets E(\text{generated\_definition}(t,s))$
\State $z_{\mathrm{sent}} \gets E(s)$
\State $\mathbf{p}_v \gets c_v(z_v)$ for each $v$
\State $\tilde{x} \gets [\mathbf{p}_{\mathrm{term}};\mathbf{p}_{\mathrm{def}};\mathbf{p}_{\mathrm{genDef}};\mathbf{p}_{\mathrm{sent}}]$
\State $\hat{y} \gets \lambda(\tilde{x})$
\State \Return $\hat{y}$
\end{algorithmic}
\end{algorithm}

\section{Dataset Details}
\label{sec:dataset_details}

Table~\ref{tab:dataset_hatewic} summarises the HateWiC corpus
statistics.

\begin{table}[htpb]
\centering
\caption{HateWiC dataset summary.}
\label{tab:dataset_hatewic}
\small
\setlength{\tabcolsep}{4pt}
\renewcommand{\arraystretch}{1.15}
\begin{tabular}{p{0.36\columnwidth} p{0.58\columnwidth}}
\toprule
\textbf{Property} & \textbf{HateWiC} \\
\midrule
Language         & English \\
Source           & Wiktionary usage examples \\
Sentences        & $\sim$4{.}000 \\
Instances        & $\sim$12{.}000 (multiple annotations) \\
Annotators       & 3 per sentence, diverse backgrounds \\
Task             & Binary classification (majority vote or
                   subjective) \\
\bottomrule
\end{tabular}
\end{table}

The contrast between the two evaluation settings can be illustrated
with two sentences from the corpus that share the anchor
\emph{carrot cruncher} and its lexicographic definition
(\textit{``someone from a rural background''}):

\begin{itemize}[leftmargin=1.2em,itemsep=2pt,topsep=2pt]
  \item \emph{``Me having an up to date style even though I've
    turned into a carrot cruncher.''} --- all three annotators
    label this as \emph{Not hateful}; the majority-vote label is
    therefore \emph{non-hateful}, and the three subjective
    annotations agree.
  \item \emph{``You're a friggn' carrot cruncher and you support
    the bloody scally's.''} --- all three annotators label this as
    \emph{Strongly hateful}; the majority-vote label is
    \emph{hateful}, and the three subjective annotations again
    agree.
\end{itemize}
Both instances share the same anchor and the same lexicographic
definition; the label is determined entirely by context. Cases
where annotators disagree are precisely those in which the
\emph{subjective} setting diverges from the \emph{majority-vote}
setting and become diagnostic for the contribution of context-aware
modelling.

\section{Instance-Level Analysis: Hardness under Source Addition}
\label{sec:instance_hardness}

\noindent \textbf{Protocol.}
For every instance we measure instance hardness
$\mathrm{IH} = 1 - p_{\mathcal{L}}(y_{\mathrm{true}} \mid x)$
\citep{smith2014instance}, with the probability taken out-of-fold and
averaged over a pool $\mathcal{L}$ of four learners (logistic
regression, $k$-NN, extremely randomised trees, Gaussian naive Bayes),
so that the estimate reflects the instance rather than the inductive
bias of a single classifier.
As a learner-free control we also compute kDN, the fraction of the five
nearest cosine neighbours carrying a different label; kDN tracks IH
throughout ($\rho \approx 0.5$--$0.69$), indicating that the effects
below follow the geometry of the embedding space rather than a single
decision boundary.
Each source is a 768-dimensional block, $L_2$-normalised before
concatenation, so that adding a block changes the information available
rather than the relative scale of the blocks.
All conditions share the same instance ids, the same 10 aligned folds
and the same majority labels, so every comparison is paired instance by
instance.
We report the mean $\Delta \mathrm{IH}$ obtained by adding one source to
every base feature set in which that source is absent; negative values
mean the source makes instances easier.
Except where a $p$-value is given, the numbers are descriptive summaries
over the evaluated configurations.

The experimental axis is the anchor from which the anchor-dependent
sources (\texttt{def}, \texttt{genDef}, \texttt{WiC}) are derived:
\textbf{gold}, the dataset-provided Wiktionary anchor, and \textbf{LIM},
the anchor predicted by Phi-4.
We also report the intermediate condition consumed by the pipeline in
Section~\ref{subsec:results_gendef} (gold \texttt{def}/\texttt{WiC}
with LIM-anchored \texttt{genDef}).
The \texttt{sent} source is anchor-independent by construction and acts
as a control.

\begin{table}[htpb]
\centering
\caption{Mean $\Delta \mathrm{IH}$ from adding each source, averaged
over all base feature sets in which that source is absent; negative is
easier. $\dagger$: gold \texttt{def}/\texttt{WiC} with LIM-anchored
\texttt{genDef}. \emph{Note:} each average runs over base sets that may
contain the other sources, so the \texttt{def}, \texttt{WiC} and
\texttt{sent} columns differ between the \emph{gold} and $\dagger$ rows
even though those conditions share byte-identical \texttt{def} and
\texttt{WiC} blocks; the strictly comparable entries are those with
base $=$ \texttt{sent} in Table~\ref{tab:ih_crossings}.}
\label{tab:ih_delta}
\small
\setlength{\tabcolsep}{3pt}
\renewcommand{\arraystretch}{1.1}
\begin{tabular}{@{}lrrrr@{}}
\toprule
\textbf{Anchor} & \texttt{def} & \texttt{genDef} & \texttt{WiC} & \texttt{sent} \\
\midrule
\multicolumn{5}{@{}l}{\textit{hateBERT}} \\
gold            & $-0.047$ & $-0.002$ & $-0.009$ & $-0.002$ \\
gold$^{\dagger}$& $-0.050$ & $-0.003$ & $-0.011$ & $+0.002$ \\
LIM             & $+0.004$ & $-0.019$ & $-0.012$ & $-0.012$ \\
\midrule
\multicolumn{5}{@{}l}{\textit{bert-base-uncased}} \\
gold            & $-0.041$ & $-0.003$ & $-0.009$ & $-0.006$ \\
gold$^{\dagger}$& $-0.037$ & $-0.010$ & $-0.009$ & $-0.003$ \\
LIM             & $+0.004$ & $-0.028$ & $-0.009$ & $-0.018$ \\
\bottomrule
\end{tabular}
\end{table}

\noindent \textbf{Result 1: \texttt{def} is informative only when the
anchor is right.}
With the gold anchor, \texttt{def} carries the signal
(Table~\ref{tab:ih_delta}): it lowers mean IH by $0.047$ (hateBERT) and,
on its own, reaches $\mathrm{IH} = 0.296$ against $0.374$ for
\texttt{sent} alone; adding \texttt{sent} on top gives $0.306$, so
\texttt{sent} is close to redundant once \texttt{def} is present rather
than harmful.
With the LIM anchor the gain disappears: adding \texttt{def} to
\texttt{sent} gives $\Delta \mathrm{IH} = +0.003$ ($p = 0.46$, hateBERT;
$+0.003$, $p = 0.77$, \texttt{bert-base-uncased}), indistinguishable
from doing nothing.
The point estimate is positive but not separable from zero, so the claim
is that the gain vanishes, not that \texttt{def} becomes actively
harmful.
The \texttt{genDef} source moves the other way: nearly inert on gold
anchors, it becomes the largest single-source gain once the anchor is
predicted ($-0.019$ / $-0.028$), and the same pattern holds with a
larger effect under a second anchor predictor evaluated in the same
protocol ($-0.025$ / $-0.032$, both $p < 10^{-4}$).
A plausible explanation, which we do not test directly, is that a
retrieved gloss for a diverging anchor is a confident statement about a
different word, whereas a generated definition remains conditioned on
the sentence and degrades more gracefully.
The practical consequence does not depend on the mechanism:
\texttt{def} should be trusted when the anchor is, and \texttt{genDef}
when it is not, which is precisely the arbitration that Stacking learns
from data.

\begin{table}[htpb]
\centering
\caption{Instances crossing the $\mathrm{IH} = 0.5$ threshold when a
single source is added to \texttt{sent} alone. \emph{res.} $=$
hard$\rightarrow$easy (rescued), \emph{brk.} $=$ easy$\rightarrow$hard
(broken).}
\label{tab:ih_crossings}
\small
\setlength{\tabcolsep}{4pt}
\renewcommand{\arraystretch}{1.1}
\begin{tabular}{@{}llrrr@{}}
\toprule
\textbf{Added} & \textbf{Anchor} & \textbf{res.} & \textbf{brk.} & \textbf{net} \\
\midrule
\multicolumn{5}{@{}l}{\textit{hateBERT}} \\
\texttt{def}    & gold & 566 & 300 & $+266$ \\
\texttt{def}    & LIM  & 433 & 469 & $-36$  \\
\texttt{genDef} & gold & 504 & 436 & $+68$  \\
\texttt{genDef} & LIM  & 462 & 413 & $+49$  \\
\texttt{WiC}   & gold & 367 & 246 & $+121$ \\
\midrule
\multicolumn{5}{@{}l}{\textit{bert-base-uncased}} \\
\texttt{def}    & gold & 519 & 248 & $+271$ \\
\texttt{def}    & LIM  & 408 & 423 & $-15$  \\
\texttt{genDef} & gold & 456 & 346 & $+110$ \\
\texttt{genDef} & LIM  & 431 & 336 & $+95$  \\
\texttt{WiC}   & gold & 331 & 193 & $+138$ \\
\bottomrule
\end{tabular}
\end{table}

\noindent \textbf{Result 2: every average is the net of a much larger
two-way exchange.}
Table~\ref{tab:ih_crossings} counts the instances crossing the
$\mathrm{IH} = 0.5$ threshold when a source is added to \texttt{sent}
alone.
Adding the gold \texttt{def} rescues 566 instances and breaks 300
(hateBERT): a net gain of 266 built from an exchange more than three
times that size.
Under the LIM anchor the same operation rescues 433 and breaks 469.
An aggregate macro-F1 comparison cannot see either fact.
The instances that a strong source reliably breaks are a defined
population rather than a residue, and are the natural target for gating
\texttt{def} on anchor confidence or routing those instances to a
sentence-only model.
We identify this target here but do not evaluate such a gate, which we
leave to future work.

\noindent \textbf{Result 3: a small residue is label noise.}
Taking, for each instance, its minimum IH over every configuration
evaluated for an encoder gives the hardness that no combination of these
sources removes.
62 instances ($1.6\%$, hateBERT; 77, or $2.0\%$, for
\texttt{bert-base-uncased}) stay above $\mathrm{IH} = 0.5$ in every
configuration, while $55.5\%$ reach $\mathrm{IH} < 0.1$ in at least one.
That residue is characterised by annotator disagreement rather than by
any property of the sources: mean disagreement is $0.554$ among the
always-hard instances against $0.269$ for the rest.
Across all configurations, however, IH and annotator disagreement
correlate at only $\rho = 0.14$--$0.31$ (Spearman), so disagreement
explains the extreme tail but not the bulk of instance hardness, which
remains addressable by the choice and combination of sources.

The two encoders agree on the sign of every effect distinguishable from
zero. Effects near zero (the \texttt{sent} column) vary in sign across
conditions and are not interpreted here.

\section{Cross-Attention Hyperparameter Search Space}
\label{sec:hparam_space}

Table~\ref{tab:hparam_space} reports the hyperparameter search space
used by Optuna ($T{=}50$ trials, inner macro-F1 as objective) for the
Perceiver and Bidirectional cross-attention architectures.
Parameters marked with $\dagger$ are specific to the Perceiver.
The GAttention baseline uses fixed architecture parameters
(\texttt{n\_layers}{=}2, \texttt{hidden\_dims}{=}[256, 128],
\texttt{layer\_norm}{=}True, \texttt{activation}{=}ReLU,
\texttt{num\_heads}{=}1) and only the shared training parameters
are optimised.

\begin{table*}[htpb]
\centering
\caption{Hyperparameter search space for cross-attention models.
All continuous ranges use log-uniform sampling unless noted otherwise.}
\label{tab:hparam_space}
\small
\begin{tabular}{@{}lll@{}}
\toprule
\textbf{Hyperparameter} & \textbf{Type} & \textbf{Range / Values} \\
\midrule
\multicolumn{3}{l}{\textit{Architecture}} \\
\quad Attention heads $h$               & categorical  & $\{4,\,8,\,16\}$ \\
\quad Projection dim $d_\mathrm{att}$   & categorical  & $\{768,\,1024,\,2048\}$ \\
\quad FFN multiplier                    & integer      & $\{2,4,6,\ldots,16\}$ (step 2) \\
\quad MLP hidden layers                 & integer      & $[1,\, N_\mathrm{max}]$ \\
\quad MLP units per layer               & integer      & $[64,\, D_\mathrm{max}]$ (step 64) \\
\quad Layer normalisation               & categorical  & $\{\text{True},\,\text{False}\}$ \\
\quad Activation                        & categorical  & $\{\text{GELU},\,\text{ReLU}\}$ \\
\midrule
\multicolumn{3}{l}{\textit{Training}} \\
\quad Learning rate                     & float (log)  & $[10^{-5},\,10^{-3}]$ \\
\quad Epochs                            & integer      & $[30,\,150]$ \\
\quad Batch size                        & categorical  & $\{256,\,512,\,1024\}$ \\
\quad Dropout                           & float        & $[p_\mathrm{min},\,0.5]$ \\
\quad Weight decay                      & float (log)  & $[10^{-5},\,10^{-2}]$ \\
\quad Warmup ratio                      & float        & $[0.0,\,0.1]$ \\
\quad Early-stopping patience           & integer      & $[5,\,15]$ \\
\midrule
\multicolumn{3}{l}{\textit{Perceiver-specific}~$(\dagger)$} \\
\quad Latent queries $L$                & integer      & $[4,\,16]$ \\
\quad Pooling strategy                  & categorical  & $\{\text{mean},\,\text{max},\,\text{first},\,\text{sum}\}$ \\
\quad Cross-attention layers            & integer      & $[1,\,3]$ \\
\bottomrule
\end{tabular}
\end{table*}

\section{Computational Resources}
\label{sec:compute}

All experiments were conducted on a cluster under
shared-resource scheduling, meaning that individual runs were
assigned to whichever GPU was available at execution time rather
than to a fixed device. The hardware pool comprised four GPU
models: NVIDIA RTX 3060, RTX 3090, A100, and H100. RAM
consumption ranged from approximately 10\,GB to 25\,GB per run,
depending on the model configuration (encoder, fusion strategy,
and number of Optuna trials). Total wall-clock time for a complete
10-fold run varied between 1\,hour and 12\,hours, with simpler
approaches such as MCS and Stacking occupying the lower end of
this range and cross-attention architectures occupying the upper
end, due to their higher per-trial cost in the inner
hyperparameter search.

Because runs were dispatched opportunistically across the cluster,
we do not report per-configuration GPU-hours; the heterogeneous
hardware assignment makes such figures non-comparable across runs.
We note, however, that both the LLM inference stage (LIM and context-aware definition generation) and the encoder
representations were computed offline and cached prior to the
cross-validation loop, so that the reported training times reflect
only the fusion and classification stages.

\section{LIM Prediction Examples}

\label{sec:appendix_findterm_examples}

Table~\ref{tab:findterm_examples} illustrates the range of divergence patterns between the original dataset annotations and the terms predicted by each LLM. Predicted terms that differ from the annotation are not necessarily wrong, they frequently reflect legitimate alternatives, including morphological variants (\textit{blackfellow} → \textit{blackfella}), multi-word expansions (\textit{cat lady} → \textit{crazy cat lady}), and semantically equivalent reformulations (\textit{chick with a dick} → \textit{person with intersex traits}). In some cases, however, predictions diverge more substantially, capturing a related but distinct concept (\textit{crotch fruit} → \textit{poop}) or a broader category (\textit{communazi} → \textit{Nazi}). These cases highlight both the flexibility and the limitations of automated term identification against a rigid lexicographic reference.

\begin{table*}[htpb]

\centering

\caption{Examples of LIM predictions compared to the original dataset annotation. Each row shows the annotated term and the normalized term predicted by each LLM.}

\label{tab:findterm_examples}

\small

\setlength{\tabcolsep}{7pt}

\renewcommand{\arraystretch}{1.15}

\begin{tabular}{lllll}

\toprule

\textbf{Annotation} & \textbf{Falcon3} & \textbf{Gemma-3} & \textbf{Phi-4} & \textbf{Qwen2.5} \\

\midrule

artfag        & art fag       & art fag       & loser artfag                  & loser artfag \\

\midrule
cat lady      & crazy cat lady & cat lady     & crazy cat lady                & cat lady \\

\midrule
crotch fruit  & poop          & crotch fruit  & poop factory crotch fruit     & poop factory crotch fruit \\

\midrule
chick with a dick & chick     & chick with a dick & person with intersex traits & intersex \\
\midrule

AIDSer        & AIDS          & AIDS          & AIDS patient                  & AIDS \\
\midrule

blackfellow   & black fellow  & blackfella    & black person                  & blackfella \\
\midrule

Canuck        & Canadian      & Canuck        & lower class Canadian          & Canuck \\
\midrule

communazi     & Nazi          & Nazi          & neo Nazi                      & Communazi \\
\midrule

commiecrat    & Communist     & Democrat      & commiecrat                    & Communist \\
\midrule

asshat        & ass           & asshat        & asshat                        & asshole \\

\bottomrule

\end{tabular}

\end{table*}

\section{Full Tables}
\label{sec:appendix_full_deltas}

This appendix contains the complete delta tables referenced in
Sections~\ref{sec:findterm_results} and~\ref{subsec:results_gendef}.
Table~\ref{tab:delta_only_terms_nomixup} reports the full per-signal,
per-LLM macro-F1 deltas when the dataset-provided Wiktionary term is
replaced by the LIM prediction.
Table~\ref{tab:delta_unified_random_oov} reports the deltas when the
FLAN-T5 generator of the context-aware definition signal (\texttt{genDef})
is replaced by Falcon3, Gemma-3, Phi-4, or Qwen2.5.
 
\begin{table*}[htpb]
\centering
\caption{$\Delta$ Macro-F1 (\%) when replacing the
dataset-provided Wiktionary Wic with the \textit{LIM}
prediction}
\label{tab:delta_only_terms_nomixup}
\small
\setlength{\tabcolsep}{4pt}
\renewcommand{\arraystretch}{1.15}

\begin{tabular}{ll cc cc}
\toprule
& &
  \multicolumn{2}{c}{\textbf{hateBERT}} &
  \multicolumn{2}{c}{\textbf{bert-base-uncased}} \\
\cmidrule(lr){3-4} \cmidrule(lr){5-6}
\textbf{Approach} & \textbf{LLM}
  & \textit{Random} & \textit{OoV}
  & \textit{Random} & \textit{OoV} \\
\midrule
\multirow{2}{*}{\texttt{Wic}}
  & Falcon3& $+0{.}54$ & $-1{.}39$ & $+0{.}11$ & $+0{.}25$ \\
  & Gemma3 & $+4{.}84$ & $-0{.}53$ & $+9{.}00$ & $-0{.}62$ \\
  & Phi4   & $+0{.}18$ & $-0{.}97$ & $-1{.}81$ & $+0{.}57$ \\
  & Qwen2.5& $+3{.}17$ & $-0{.}19$ & $+8{.}29$ & $+1{.}06$ \\
\cmidrule(lr){1-6}

\multirow{2}{*}{\texttt{def}}
  & Falcon3& $+0{.}07$ & $+0{.}13$ & $-0{.}08$ & $-0{.}75$ \\
  & Gemma3 & $+1{.}70$ & $+0{.}28$ & $+6{.}30$ & $+0{.}83$ \\
  & Phi4   & $-0{.}27$ & $+0{.}73$ & $-0{.}50$ & $+1{.}06$ \\
  & Qwen2.5& $+6{.}09$ & $+0{.}64$ & $+6{.}31$ & $+0{.}63$ \\
\cmidrule(lr){1-6}

\multirow{2}{*}{\texttt{genDef}}
  & Falcon3& $+1{.}95$ & $+3{.}88$ & $+2{.}47$ & $+4{.}27$ \\
  & Gemma3 & $+6{.}99$ & $+4{.}85$ & $+8{.}26$ & $+5{.}34$ \\
  & Phi4   & $+3{.}00$ & $+3{.}86$ & $+3{.}66$ & $+5{.}19$ \\
  & Qwen2.5& $+1{.}58$ & $-1{.}94$ & $+3{.}17$ & $-2{.}24$ \\
\cmidrule(lr){1-6}

\multirow{2}{*}{\texttt{Wic-def}}
  & Falcon3& $+0{.}53$ & $+0{.}75$ & $-0{.}33$ & $-0{.}29$ \\
  & Gemma3 & $+5{.}97$ & $+0{.}39$ & $+5{.}62$ & $+0{.}44$ \\
  & Phi4   & $+0{.}24$ & $+0{.}08$ & $-1{.}07$ & $+0{.}29$ \\
  & Qwen2.5& $+4{.}81$ & $+0{.}93$ & $+5{.}41$ & $-0{.}09$ \\
\cmidrule(lr){1-6}

\multirow{2}{*}{\texttt{Wic-genDef}}
  & Falcon3& $+6{.}78$ & $+1{.}25$ & $+0{.}99$ & $+0{.}99$ \\
  & Gemma3 & $+6{.}22$ & $+2{.}46$ & $+1{.}93$ & $-2{.}32$ \\
  & Phi4   & $+6{.}30$ & $+1{.}71$ & $+0{.}92$ & $+1{.}33$ \\
  & Qwen2.5& $+3{.}57$ & $-0{.}47$ & $+5{.}82$ & $+0{.}58$ \\
\cmidrule(lr){1-6}

  \multirow{4}{*}{\texttt{Perceiver}}
    & Falcon3& $+5{.}66$ & $-0{.}10$ & $+3{.}84$ & $+0{.}41$ \\
    & Gemma3 & $+5{.}24$ & $-0{.}10$ & $+4{.}26$ & $+0{.}30$ \\
    & Phi4   & $+5{.}32$ & $-0{.}79$ & $+4{.}16$ & $-0{.}06$ \\
    & Qwen2.5& $-0{.}16$ & $+0{.}17$ & $+0{.}03$ & $+0{.}35$ \\
  \cmidrule(lr){1-6}
  \multirow{4}{*}{\texttt{Bidirectional}}
    & Falcon3& $+6{.}12$ & $+0{.}91$ & $+6{.}64$ & $+0{.}78$ \\
    & Gemma3 & $+6{.}37$ & $+0{.}73$ & $+6{.}09$ & $+0{.}77$ \\
    & Phi4   & $+6{.}61$ & $+1{.}08$ & $+6{.}61$ & $+0{.}96$ \\
    & Qwen2.5& $-0{.}97$ & $+0{.}47$ & $+0{.}02$ & $-0{.}43$ \\
\bottomrule
\multirow{2}{*}{\texttt{Stacking}}
  & Falcon3& $-0{.}38$ & $+0{.}48$ & $+0{.}61$ & $+0{.}65$ \\
  & Gemma3 & $+7{.}62$ & $+0{.}91$ & $+6{.}87$ & $+1{.}01$ \\
  & Phi4   & $-0{.}19$ & $+1{.}21$ & $+0{.}51$ & $+0{.}62$ \\
  & Qwen2.5& $+0{.}13$ & $+0{.}07$ & $+0{.}15$ & $+0{.}67$ \\

\bottomrule
\end{tabular}
\end{table*}

  \begin{table*}[htpb]
  \centering
  \caption{$\Delta$ Macro-F1 (\%) scores on HateWiC comparing the Random CV and Out-of-Vocabulary (OoV) evaluation protocols. For the \texttt{genDef} and \texttt{term-genDef} views, the delta ($\Delta$) is computed relative to the corresponding baseline view derived from the HateWiC dataset configurations. This configuration evaluates downstream performance variations using both LLM-predicted target terms and LLM-generated definitions.}
  \label{tab:delta_unified_random_oov}
  \small
  \setlength{\tabcolsep}{4pt}
  \renewcommand{\arraystretch}{1.15}
  \begin{tabular}{ll cc cc}
  \toprule
  & & \multicolumn{2}{c}{\textbf{hateBERT}} & \multicolumn{2}{c}{\textbf{bert-base-uncased}} \\
  \cmidrule(lr){3-4} \cmidrule(lr){5-6}
  \textbf{Approach} & \textbf{LLM} & \textit{Random} & \textit{OoV} & \textit{Random} & \textit{OoV} \\
  \midrule
  \multirow{4}{*}{\texttt{genDef}}
    & Falcon3& $+2{.}37$ & $+4{.}04$ & $+2{.}82$ & $+3{.}77$ \\
    & Gemma3 & $+3{.}01$ & $+4{.}84$ & $+2{.}94$ & $+5{.}93$ \\
    & Phi4   & $+3{.}06$ & $+4{.}11$ & $+3{.}31$ & $+2{.}64$ \\
    & Qwen2.5& $+3{.}65$ & $-4{.}37$ & $+4{.}12$ & $-6{.}36$ \\
  \cmidrule(lr){1-6}
  \multirow{4}{*}{\texttt{WiC-genDef}}
    & Falcon3& $+6{.}14$ & $-2{.}25$ & $+0{.}25$ & $+1{.}02$ \\
    & Gemma3 & $+5{.}31$ & $+1{.}32$ & $+1{.}21$ & $+1{.}09$ \\
    & Phi4   & $+6{.}13$ & $+1{.}45$ & $+1{.}19$ & $+1{.}02$ \\
    & Qwen2.5& $-0{.}11$ & $+0{.}46$ & $+6{.}24$   & $+0{.}84$ \\
  \bottomrule
  \multirow{4}{*}{\texttt{Perceiver}}
    & Falcon3& $+5{.}66$ & $-0{.}11$ & $+3{.}84$ & $+0{.}41$ \\
    & Gemma3 & $+5{.}4$  & $-0{.}10$ & $+4{.}26$ & $+0{.}30$ \\
    & Phi4   & $+5{.}32$ & $-0{.}79$ & $+4{.}16$ & $-0{.}06$ \\
    & Qwen2.5& $+5{.}25$ & $-1{.}42$ & $+4{.}03$ & $-1{.}38$ \\
  \cmidrule(lr){1-6}
  \multirow{4}{*}{\texttt{Bidirectional}}
    & Falcon3& $+6{.}12$ & $+0{.}91$ & $+6{.}64$ & $+0{.}78$ \\
    & Gemma3 & $+6{.}37$ & $+0{.}73$ & $+6{.}09$ & $+0{.}77$ \\
    & Phi4   & $+6{.}61$ & $+1{.}08$ & $+6{.}61$ & $+0{.}96$ \\
    & Qwen2.5& $+5{.}91$ & $+1{.}75$ & $+5{.}77$ & $+0{.}02$ \\
  \bottomrule
  \multirow{4}{*}{\texttt{Stacking}}
    & Falcon3& $+0{.}40$ & $+0{.}71$ & $+0{.}16$ & $+0{.}55$ \\
    & Gemma3 & $+0{.}20$ & $+0{.}84$ & $+0{.}80$ & $+1{.}15$ \\
    & Phi4   & $+0{.}52$ & $+0{.}16$ & $+0{.}52$ & $+1{.}36$ \\
    & Qwen2.5& $+7{.}22$ & $+0{.}37$ & $+6{.}27$ & $+0{.}25$ \\
  \bottomrule
  \end{tabular}
  \end{table*}

\section{Qualitative Analysis}
\label{sec:qualitative}

To better understand the architectural gains provided by the multi-signal fusion, we analyze instances where standard approaches fail but Stacking succeeds. Table~\ref{tab:qualitative} presents three illustrative examples where the target term carries contextual toxicity.

These instances illustrate some of the challenges in combining semantic signals. While dual-signal concatenation (\texttt{Wic-def}) achieves strong overall metrics across the dataset, its performance can occasionally degrade in specific cases where conflicting signals are merged. For example, in the cases of \textit{gunloon} and \textit{holy roller}, the dictionary definition (\texttt{def}) alone correctly flags the toxic semantic anchor; however, simple concatenation (\texttt{Wic-def}) yields a false negative in these instances.

These examples also underscore the latent potential of LLM-generated definitions (\texttt{genDef}). Although earlier results indicate that generation quality can act as a bottleneck, this signal should not be discarded; rather, it offers a promising avenue for capturing dynamic or highly contextual toxicity that formal dictionaries typically miss. In the third example (canonical target: \textit{IDiot}), LIM extracts the broader phrase \textit{idiot bibliolatry}. Since this is an out-of-vocabulary slang, the standard dictionary signal fails, yet the context-aware \texttt{genDef} captures the derogatory intent. 

Ultimately, the Stacking architecture appears better equipped to arbitrate these conflicting signals. Rather than uniformly mixing features, the meta-learner likely learns to weigh the signals dynamically, utilizing the \texttt{genDef} signal to preserve classification accuracy in these edge cases. This reinforces that lexical-level hate speech detection is a non-trivial task, and suggests that it fundamentally benefits from flexible multi-signal fusion methods.

This architectural flexibility is particularly relevant when evaluating the link between term extraction and final sentence classification. An analysis of the HateWiC dataset reveals 161 terms voted as non-hostile by the majority of human annotators, including 43 terms unanimously marked as purely benign. Consequently, pinpointing the lexical anchor annotated in the database does not strictly determine downstream success. For instance, missing the target term under exact matching criteria led to a classification error of only 15.9\%. This indicates that the models do not operate with a rigid dependency on a keyword. The fusion of diverse semantic signals essentially creates a robust safety net, enabling the system to correctly identify malicious intent.

\begin{table*}[htpb]

\centering

\small

\begin{tabular}{p{5cm} p{2cm} c cccc c}

\toprule

\textbf{Instance} & \textbf{Normalized Term} & \textbf{Label} & \textbf{Sent.} & \textbf{Def.} & \textbf{Term+Def} & \textbf{genDef} & \textbf{Stacking} \\

\midrule

\textit{``Of course, to a \textbf{gunloon}, freedom is defined by gun ownership.''} 

& gun nut & 1 & 0 & 1 & 0 & 1 & \textbf{1} \\

\addlinespace

\textit{``He told her the Methodist had at last broken down and cut the strip of grass himself. Mother believed it but wasn't pleased; she talked all the rest of the day and off and on all week about suing the old \textbf{holy roller}.''} 

& holy roller & 1 & 0 & 1 & 0 & 1 & \textbf{1} \\

\addlinespace

\textit{``Thus all sciences, including evolution, are guided by the available objective physical evidence while all creationism regularly rejects any implications of objective physical evidence which does not support their \textbf{IDiot} Bibliolatry.''} 

& idiot bibliolatry & 1 & 0 & 0 & 0 & 1 & \textbf{1} \\

\bottomrule

\end{tabular}

\caption{Qualitative examples from HateWiC comparing individual signals, dual-signal concatenation and Stacking. The ``Normalized Term'' column displays the specific lexical anchor automatically extracted and normalized by LIM powered by Phi-4. Original HateWiC target terms are highlighted in \textbf{bold} within the instance text. Phi-4 was also used to produce the generated definition signal (\texttt{genDef}). `1' indicates a hate speech prediction and `0' indicates non-hate.}

\label{tab:qualitative}
\end{table*}

\section{Qualitative Examples: GenDef Comparison}
\label{sec:appendix_gendef_examples}

Table~\ref{tab:gendef_phi4_vs_flant5} illustrates representative cases 
where Phi-4's context-aware definition outperforms the FlanT5 baseline. 
FlanT5 frequently produces hallucinated or overly generic definitions, 
whereas Phi-4 recovers the derogatory sense relevant to the hate speech 
detection task.

\begin{table*}[htpb]
\centering
\caption{Examples where Phi-4's generated definition (\textsc{GenDef}) outperforms the original FlanT5 baseline. Each row shows the sentence containing the hateful term (in \textbf{bold}), the FlanT5 definition (original), and the Phi-4 definition (ours).}
\label{tab:gendef_phi4_vs_flant5}
\small
\begin{tabular}{>{\raggedright\arraybackslash}p{0.34\linewidth}
                >{\raggedright\arraybackslash}p{0.24\linewidth}
                >{\raggedright\arraybackslash}p{0.34\linewidth}}
\toprule
\textbf{Sentence} & \textbf{FlanT5 (original)} & \textbf{Phi-4 (ours)} \\
\midrule
This is no huge overgrown \textbf{abbey-lubber}.
  & A plant of the genus Abbey.
  & \textit{(archaic)} A clumsy or lazy person. \textit{(nautical)} An inexperienced or novice sailor; a landlubber. \\
{[\ldots]} he spots an \textbf{Aberzombie} in the house.
  & A zombie.
  & \textit{(slang, derogatory)} An unthinking conformist who wears fashions from or in the style of Abercrombie \& Fitch. \\
Any \textbf{Ah Tiong} could have solved the problem[\ldots]
  & A member of the governing dynasty of Singapore.
  & \textit{(Singapore, Malaysia, derogatory, ethnic slur)} A mainland Chinese person. \\
You're an \textbf{ambulance chaser} with a rank. You're nothing.
  & One who chases.
  & \textit{(derogatory)} An unethical attorney who solicits business at accident scenes or hospitals. \\
We annoyed the \textbf{antilifers} with prolife/family literature[\ldots]
  & One who opposes the practice of killing animals.
  & \textit{(derogatory)} A person who holds pro-choice beliefs. \\
{[\ldots]} the thought of fucking another \textbf{artfag}[\ldots]
  & A person characterized by excessively sexual activity.
  & \textit{(slang, vulgar, derogatory)} A pretentious artist or person interested in the arts. \\
{[\ldots]} hundreds of thousands of \textbf{anchor babies} born to illegal-alien mothers.
  & A baby born illegally.
  & \textit{(US, often derogatory)} A child born to a non-citizen mother in a country that grants birthright citizenship. \\
\bottomrule
\end{tabular}
\end{table*}

\section{Per-Source Discriminability: Centroid Geometry}
\label{sec:centroid_analysis}

\begin{figure*}[h]
    \centering
    \includegraphics[width=0.8\textwidth]{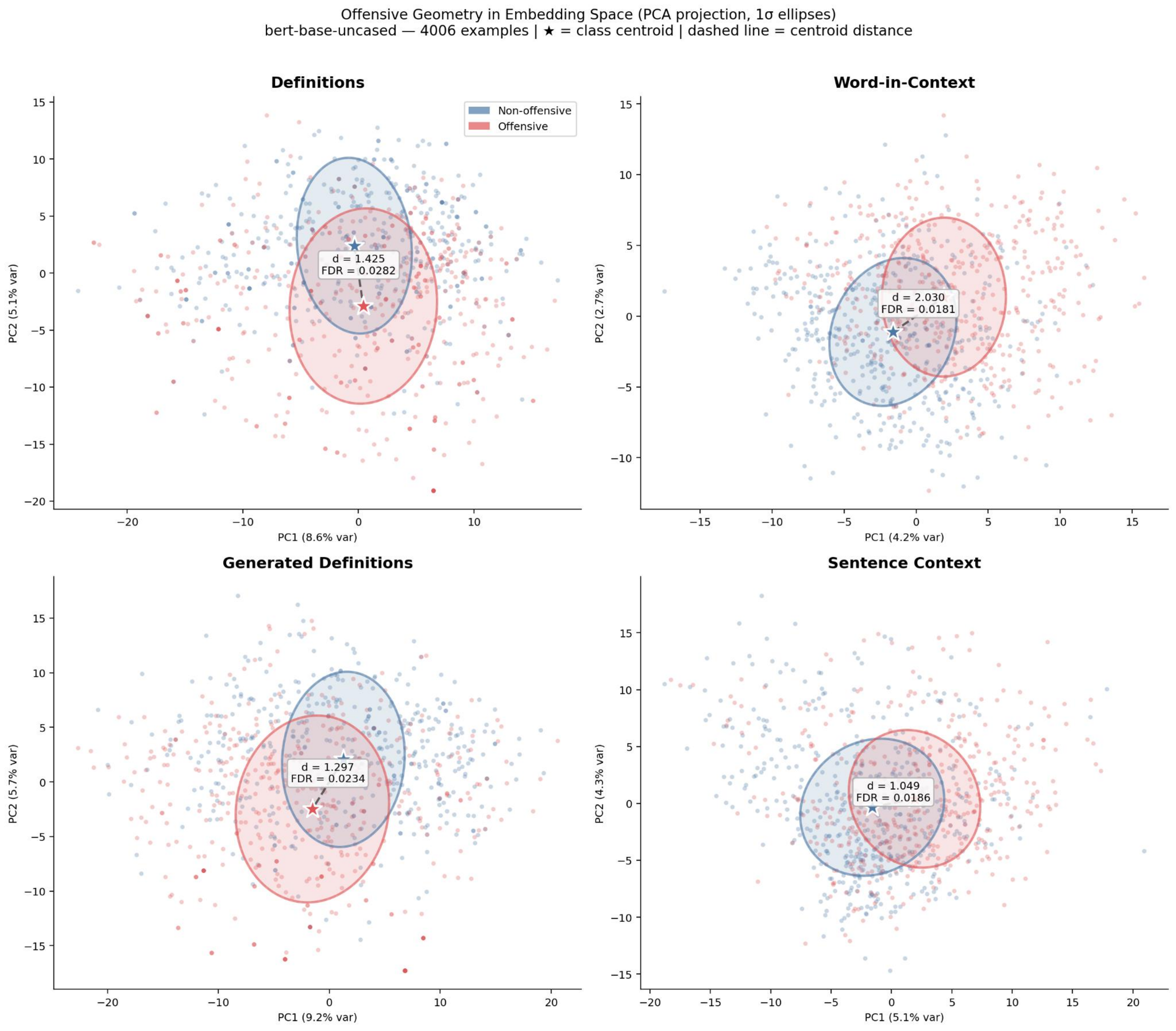}
    \includegraphics[width=0.8\textwidth]{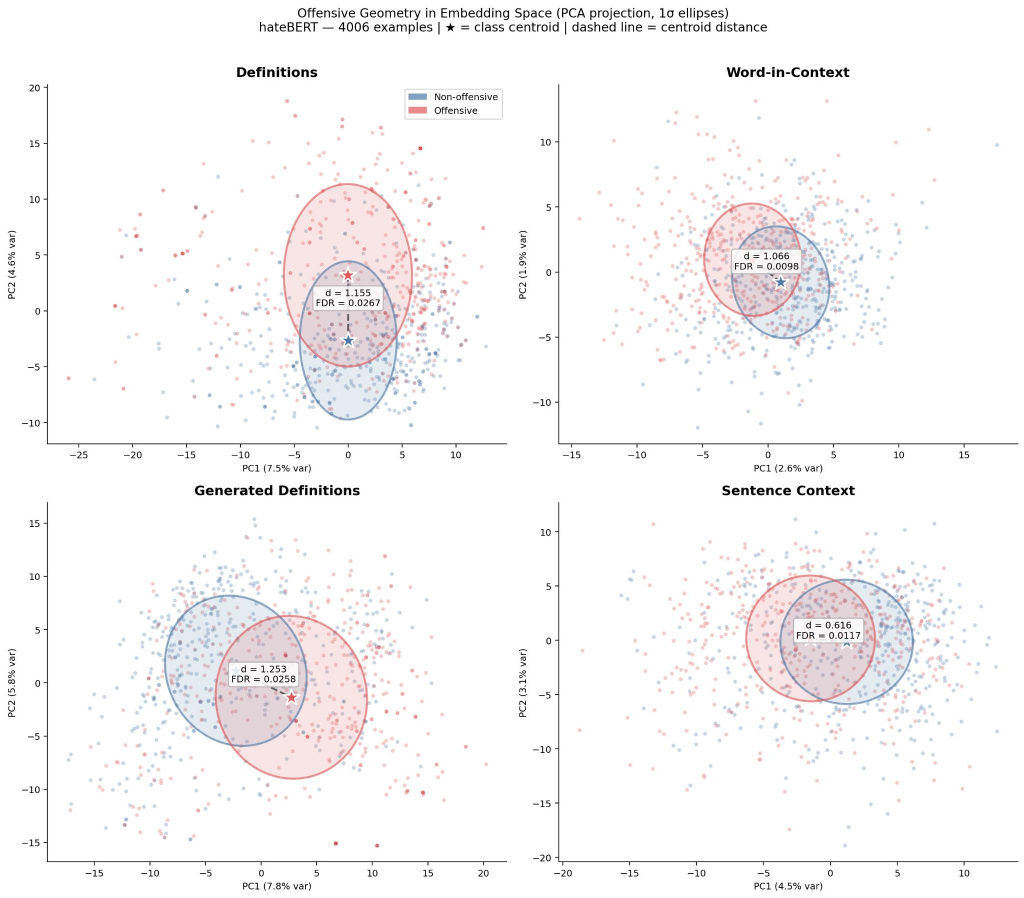}
    \caption{PCA projection (2D) of offensive and
    non-offensive embeddings per source, with 1$\sigma$
    concentration ellipses and class centroids ($\star$).
    $d$ = centroid distance; FDR = FDR-corrected $p$-value
    for centroid separation. Top: \texttt{bert-base-uncased};
    bottom: \texttt{hateBERT}.}
    \label{fig:centroid_geometry}
\end{figure*}

To characterise the discriminative signal carried by each
source individually, we project offensive and non-offensive
embeddings onto the first two principal
components~\citep{pearson1901pca} and report class-conditional
centroids and 1$\sigma$ concentration ellipses
(Figure~\ref{fig:centroid_geometry}). All four sources
exhibit statistically significant centroid separation
(FDR-corrected $p < 0.05$ under both encoders), confirming
that no source is uninformative in isolation. Centroid distance is largest for \texttt{Word-In-Context} 
($d = 2.03$,\texttt{bert-base-uncased}), followed by \texttt{Definitions}
($d = 1.43$) and \texttt{Generated Definitions} ($d = 1.30$),
with \texttt{Sentence Context} showing the smallest separation
($d = 1.05$). The ranking is consistent across encoders,
though \texttt{hateBERT} produces tighter, more concentrated
clusters, reflecting its domain-adapted pre-training on
abusive language. The variation in centroid distances across
sources explains why no single source dominates in
Table~\ref{tab:comparativo_random_oov_baseline} and why
multi-source fusion consistently outperforms any individual
source.

\section{Full Subjective Scenario Results}
\label{sec:appendix_subjective}

This appendix provides the complete subjective-scenario results
summarized in Section~\ref{sec:resultados}. Table~\ref{tab:comparativo_random_oov_subjective}
reports all evaluated source combinations under Random CV and OoV.
Table~\ref{tab:subjective_comparison} reports the full comparison
with HWV baselines and all selected MLP variants.

\begin{table*}[htpb]
\centering
\caption{Macro-F1 (\%) scores on HateWiC (subjective scenario) comparing the Random CV and Out-of-Vocabulary (OoV) evaluation protocols. Values represent the mean (standard deviation) across 10 folds. Wilcoxon signed-rank test symbols ($\alpha = 0.05$) compare each approach against \texttt{Stacking} within the same backbone and evaluation protocol: $-$ indicates statistically inferior performance, $+$ indicates statistically superior performance, and $\circ$ denotes no statistically significant difference. The \texttt{Stacking} row is the reference and therefore has no symbol. The best overall result is highlighted in bold. Embeddings used: (\texttt{def}), \texttt{WiC}, \texttt{generated\_definitions} (\texttt{genDef}), \texttt{sentence} (\texttt{sent}), \texttt{targets} (\texttt{ann}).}
\label{tab:comparativo_random_oov_subjective}
\small
\setlength{\tabcolsep}{4pt}
\renewcommand{\arraystretch}{1.15}
\begin{tabular}{ll cc cc}
\toprule
& & \multicolumn{2}{c}{\textbf{hateBERT}} & \multicolumn{2}{c}{\textbf{bert-base-uncased}} \\
\cmidrule(lr){3-4} \cmidrule(lr){5-6}
\textbf{Type} & \textbf{Approach} & \textit{Random} & \textit{OoV} & \textit{Random} & \textit{OoV} \\
\midrule
\multirow{12}{*}{\textit{Baseline}}
  & \texttt{(HW) def}
    & $75{.}48\,(1{.}60)^{-}$ & $72{.}64\,(3{.}72)^{-}$
    & $74{.}91\,(1{.}62)^{-}$ & $71{.}74\,(2{.}84)^{-}$ \\
  & \texttt{(HW) WiC}
    & $72{.}16\,(2{.}14)^{-}$ & $70{.}00\,(1{.}50)^{-}$
    & $71{.}94\,(2{.}24)^{-}$ & $69{.}26\,(2{.}65)^{-}$ \\
  & \texttt{(HW) genDef}
    & $66{.}78\,(2{.}68)^{-}$ & $64{.}68\,(3{.}82)^{-}$
    & $67{.}97\,(1{.}53)^{-}$ & $65{.}82\,(3{.}79)^{-}$ \\
  & \texttt{sent}
    & $71{.}03\,(1{.}17)^{-}$ & $70{.}07\,(2{.}63)^{-}$
    & $69{.}99\,(2{.}26)^{-}$ & $69{.}22\,(2{.}69)^{-}$ \\
  & \texttt{(HW) ann-def}
    & $76{.}41\,(1{.}22)^{-}$ & $70{.}16\,(12{.}44)^{-}$
    & $75{.}73\,(1{.}12)^{-}$ & $73{.}42\,(2{.}90)^{-}$ \\
  & \texttt{(HW) ann-WiC}
    & $73{.}61\,(1{.}18)^{-}$ & $71{.}54\,(2{.}13)^{-}$
    & $72{.}64\,(2{.}37)^{-}$ & $70{.}92\,(2{.}06)^{-}$ \\
  & \texttt{(HW) ann-genDef}
    & $69{.}97\,(1{.}66)^{-}$ & $66{.}59\,(3{.}55)^{-}$
    & $70{.}54\,(1{.}78)^{-}$ & $67{.}06\,(3{.}82)^{-}$ \\
  & \texttt{(HW) ann-sent}
    & $72{.}95\,(1{.}17)^{-}$ & $72{.}03\,(1{.}91)^{-}$
    & $71{.}67\,(2{.}04)^{-}$ & $71{.}98\,(2{.}05)^{-}$ \\
  & \texttt{(HW) WiC-def}
    & $76{.}21\,(1{.}31)^{-}$ & $74{.}73\,(2{.}73)^{-}$
    & $72{.}08\,(13{.}34)^{-}$ & $74{.}73\,(2{.}67)^{-}$ \\
  & \texttt{(HW) WiC-genDef}
    & $72{.}71\,(1{.}95)^{-}$ & $71{.}60\,(3{.}17)^{-}$
    & $72{.}93\,(1{.}93)^{-}$ & $71{.}28\,(3{.}72)^{-}$ \\
  & \texttt{(HW) ann-WiC-genDef}
    & $73{.}06\,(2{.}27)^{-}$ & $71{.}11\,(2{.}80)^{-}$
    & $73{.}62\,(1{.}35)^{-}$ & $71{.}51\,(2{.}49)^{-}$ \\
  & \texttt{(HW) ann-WiC-def}
    & $76{.}88\,(1{.}47)^{-}$ & $75{.}90\,(1{.}90)^{\circ}$
    & $76{.}20\,(1{.}01)^{-}$ & $74{.}42\,(2{.}05)^{-}$ \\
\midrule
\multirow{1}{*}{\textit{Cross-Attention}}
  & Perceiver
    & $76{.}47\,(2{.}05)^{-}$ & $75{.}05\,(3{.}29)^{-}$
    & $76{.}43\,(1{.}66)^{\circ}$ & $75{.}07\,(2{.}63)^{-}$ \\
\midrule
\textit{Meta-learning}
  & Stacking
    & $\mathbf{78{.}37}\,(1{.}41)$ & $77{.}01\,(2{.}61)$
    & $77{.}50\,(1{.}36)$ & $76{.}53\,(2{.}56)$ \\
\bottomrule
\end{tabular}
\end{table*}

\begin{table*}[htpb]
    \centering
    \caption{%
      Accuracy (\%) and Annotator Agreement (AA) on HateWiC under the instance-based
      80--10--10 protocol, replicating \citet{hoeken-etal-2025-just} (\textbf{HWV}).
      HWV values are taken from their published results; LimFuse uses hateBERT embeddings
      across 10 folds (aggregate).
      $\alpha_{\text{human}} = 0.452$ (Krippendorff's $\alpha$ on HateWiC).
      Best per-column value in \textbf{bold}; best within each section \underline{underlined}.
    }
    \label{tab:subjective_comparison}
    \small
    \setlength{\tabcolsep}{6pt}
    \renewcommand{\arraystretch}{1.15}
    \begin{tabular}{llcc}
    \toprule
    \textbf{Type} & \textbf{Approach} & \textbf{Acc (\%)} & \textbf{AA} \\
    \midrule
    \multirow{6}{*}{\textit{HWV Baseline}}
      & WiC                                        & 65.00             & 0.452 \\
      & WikDef                                     & 67.13             & 0.452 \\
      & WiC + WikDef                               & 70.03             & 0.452 \\
      & WiC + ann\textsubscript{id}                & 66.39             & 0.670 \\
      & WikDef + ann\textsubscript{id}             & 68.28             & \textbf{0.732} \\
      & WiC + WikDef + ann\textsubscript{id}       & \underline{70.42} & 0.638 \\
    \midrule
    \multirow{4}{*}{\textit{MLP (no annotator)}}
      & \texttt{def}                               & 74.66             & \multirow{4}{*}{0.452} \\
      & \texttt{WiC}                               & 71.75             & \\
      & \texttt{WiC+def}                           & \underline{75.21} & \\
      & \texttt{sent}                              & 71.28             & \\
    \midrule
    \multirow{5}{*}{\textit{MLP (w/ annotator profile)}}
      & \texttt{def+profile}                       & 73.65             & 0.650 \\
      & \texttt{WiC+profile}                       & 72.99             & 0.659 \\
      & \texttt{WiC+def+profile}                   & \underline{76.45} & 0.623 \\
      & \texttt{genDef+profile}                    & 68.71             & 0.693 \\
      & \texttt{sent+profile}                      & 72.72             & \underline{0.701} \\
    \midrule
    \textit{Meta-learning}
      & \texttt{Stacking (all+profile)}            & \textbf{77.69}    & 0.693 \\
    \bottomrule
    \end{tabular}
  \end{table*}

\section{Use of AI Assistants}
\label{sec:ai_assistants}

The authors used AI-based assistants, namely ChatGPT and Grammarly, to support manuscript writing and code development. Writing-related tasks included grammar correction, sentence restructuring, and ensuring notation consistency. Coding assistance was used for data analysis and code documentation. For Figures~\ref{fig:lim_intro} and~\ref{fig:pipeline}, AI assistance was limited to visual refinement, including improving image quality and organizing color schemes; it was not used to generate the figures. All content, figures, and code were reviewed, verified, and finalized by the authors.

\section{Ethical Use of Artifacts}
\label{app:artifact-use}

All artifacts employed in this work are used consistently with their intended research purpose.
\textbf{HateWiC} is used strictly as a lexical hate speech benchmark, which aligns directly with the dataset's original design for studying hate speech at the word and expression level.
Pretrained language encoders are used solely to extract contextual representations for downstream analysis, and large language models (LLMs) are used for target-term identification and context-aware hate-term definition generation, both standard applications within NLP research.

No artifact is redistributed outside the scope of this work.
Derivative outputs, such as generated definitions and model predictions, are reported either in aggregate through quantitative metrics or as selected qualitative examples for illustrative purposes only.
This usage pattern is consistent with the intended purpose of all artifacts involved, and no artifact is applied to tasks beyond the experimental scope described in this paper.

We also considered the licenses and terms of use of all artifacts employed in this work. \textbf{HateWiC} and \textbf{HWV} are used according to their original research purpose and citation requirements. Wiktionary definitions
are accessed through the public Wiktionary API, and the LLMs and pretrained encoders are used through their official repositories, whose licenses and model cards define the applicable terms of use. Our released code is provided for research and reproducibility purposes, under the license specified in the accompanying repository.
\end{document}